\documentclass[10pt]{article}

\usepackage{microtype}
\usepackage{graphicx}
\usepackage{subcaption}
\usepackage{booktabs} 

\usepackage[preprint]{tmlr}

\usepackage{hyperref}
\usepackage{url}
\hypersetup{colorlinks=true,linkcolor=blue!60!black,citecolor=blue!60!black,urlcolor=blue!60!black}
\let\cite\citep

\usepackage{amsmath}
\usepackage{amssymb}
\usepackage{mathtools}
\usepackage{amsthm}

\usepackage[capitalize,noabbrev]{cleveref}

\theoremstyle{plain}
\newtheorem{theorem}{Theorem}[section]
\newtheorem{proposition}[theorem]{Proposition}

\theoremstyle{definition}

\newtheorem{assumption}[theorem]{Assumption}
\theoremstyle{remark}
\newtheorem{remark}[theorem]{Remark}

\usepackage[textsize=tiny]{todonotes}

\title{Models Seeing Red: \\
  Causal Evaluation of Model Capabilities Using Label \\Randomization with an Application to VLMs}

\author{\name Nicholas H. Tenev \email nicholas.tenev@protonmail.ch \\
  \addr Office of the Comptroller of the Currency, United States\thanks{The views expressed in this paper are my own and do not represent the views of the OCC, the Department of the Treasury, or the United States government. This paper is the result of my independent research and has not been reviewed by the OCC.}}

\def\month{11}  
\def\year{2026} 
\def\openreview{\url{https://openreview.net/forum?id=XXXX}} 

\begin{document}

\maketitle

\begin{abstract}
	This paper documents a novel error pattern in some modern vision-language models (OpenAI GPT-6 Sol and DeepSeek V4.1 Flash): they systematically misidentify negative numbers in a spreadsheet as red regardless of actual color (38 times as often as positive numbers), predominantly when no actual red numbers are present. The pattern even extends to settings with no spreadsheet cues, such as a paragraph of text, though to a lesser degree. Other models (Anthropic Sonnet 5.5 and Google Gemini 3.8 Flash) did not make similar errors in the most recent round of testing, though previous versions of these models did. Building from this example, we propose a model evaluation method adapted from the treatment effect literature: synthetic randomization of outcomes (labels) can reveal when a model is relying on correlates to predict a specific outcome, and placebo testing (e.g. with no red numbers) can overcome interdependence of model predictions within a test sample. Unlike existing methods that use real-world examples for testing, which may contain unknown correlation between features, we provide a generalizable causal framework for evaluating a model's performance on a specific capability.
\end{abstract}

\section{Introduction}
Compared to single-purpose models, the promise of generalist artificial intelligence (AI) is distinguished by its use of various capabilities in concert to accomplish tasks. Testing each capability can be a challenge, however, precisely because of their bundling.\footnote{AI tools were used as follows. The response encoder and the analysis code were written with an AI coding assistant (Claude Opus 5.5, in Claude Code), which also performed a first reading of the Section \ref{sec:format} false positives, with author spot-checking. Claude Sonnet 5.5 agents were used as second readers of model responses (Section~\ref{sec:second-reader}). Claude Opus 5.5 and Fable 5.1 were used for literature review, drafting, and assistance with proofs. All labels decided by hand, rulings on disagreements, and the paper's ideas, claims, and conclusions are the author's own; the author reviewed the code and is responsible for all content.} Consider the ability to see color. If we give a model an image and it correctly identifies the red elements when asked, it might seem natural to infer that it can reliably distinguish colors. However, the model may be using correlates of color instead, like the example of rats using smell to navigate a color-coded maze \cite{geirhos2020shortcut}. We test four VLMs (Anthropic Claude Sonnet 5.5, Google Gemini 3.8 Flash, OpenAI GPT-6 Sol, and DeepSeek V4.1 Flash) by prompting them with images of spreadsheets and asking them to list the numbers that are red. The latter two misidentify negative numbers as red far more often (38 times\footnote{Pooling all four models and all combinations of red and negative cells; see Table~\ref{tab:robustness_fp}.}) than positive numbers, predominantly when no actual red numbers are present. The misidentification of negatives as red is even stronger when negatives are denoted with parentheses (a convention used by Microsoft Excel for red negatives) rather than a minus sign. The errors extend to other settings as well, such as a plain list of numbers or even a paragraph, albeit to a lesser extent. 

Using real-world examples for testing has an obvious advantage: these are the sorts of instances the model is likely to encounter in production. However, the unanticipated correlations they include can present a challenge to isolating individual model capabilities.
To overcome this, we frame the problem through the lens of treatment effect estimation. The randomized controlled trial has long been recognized as a powerful methodology for estimating treatment effects \cite{imbens2009recent}, and we show that this approach is useful for model capability evaluation as well. Randomizing the feature of interest (here, red numbers in a spreadsheet) in test data yields a causal estimate of the model's capability to identify that feature, which we show to be much worse than the model's ability to identify the same feature in test data mimicking real-world instances. Furthermore, randomizing our hypothesized confounding variable (negative numbers), we show that negative numbers are indeed the primary cause of misidentification. The extent of misidentification depends on the number of negative numbers present in a prompt as well as the number of numbers actually colored red, showcasing interaction effects (similar to peer effects) between the two. In some cases the interaction effect is stark: when negatives are marked with a minus sign, errors occur almost exclusively when no number is actually red, highlighting the importance of placebo testing.

\section{Theoretical framework}

\subsection{Model capability testing as treatment effect estimation}
We start by presenting an analogy between model capability evaluation and treatment effect estimation. First, consider the model capability evaluation setting. Typically, a researcher is  interested in testing whether a model $f\left(X,T\right)$ that accepts prompts with features $T$ and $X$ (where $T$ is the feature of interest, and $X$ are other features) will return an output $Y$ that is equal to the correct answer $\tilde{Y}\left(T\right)$. In our running example, $T$ is the color of the numbers, $\tilde{Y}$ is a list of the numbers that are colored red, $Y$ is the list the model outputs, and $X$ is all other features of the prompt (e.g. the text of the prompt, the numbers themselves, whether they are negative, etc.).

In the treatment effect literature, a researcher is typically interested in studying the effect of treatment $T$ on outcome $Y$, which has a data-generating process $Y=f\left(X,T\right)$ that may depend on the treatment $T$ as well as other covariates $X$. The researcher typically tests the null hypothesis that $Y$ is invariant to $T$---that is, equal to some $\tilde{Y}\left(X\right)$ that depends on $X$ but not $T$. If $Y$ does in fact vary with $T$, the extent to which it does is called the treatment effect.

Table \ref{tab:analogy} shows the mapping between model capability evaluation and treatment effect estimation. Given this mapping, we can apply results from the vast literature on causal inference to the task of evaluating model capabilities.

\begin{table*}[h]
	\caption{Analogues between model capability evaluation and treatment effect estimation.}
	\label{tab:analogy}
	\begin{center}
		\begin{small}
				\begin{tabular}{ccc}
					\toprule
					   & Model Capability Evaluation & Treatment Effect Estimation\\
					\midrule
					$T$ & Feature of interest in prompt & Treatment \\
					$X$ & Other prompt features & Covariates \\
										$Y$ & Output & Outcome \\
					$f\left(X, T\right)$ & Model & Data-generating process \\
					$\tilde{Y}$ & Ground truth (label) & Fixed outcome (null hypothesis) \\
					Hypothesis to test & $Y=\tilde{Y}\left(T\right)$ $\forall T$ & $Y=\tilde{Y}$ $\forall T$ \\
					\bottomrule
				\end{tabular}
		\end{small}
	\end{center}
	\vskip -0.1in
\end{table*}

\subsection{Formal identification}\label{sec:formal}

To apply the causal inference framework to our setting---testing VLMs' ability to distinguish red numbers in a spreadsheet---we adopt the following notation. A test spreadsheet $j$ (for $j = 1, \ldots, M$) contains $N$ cells indexed $i = 1, \ldots, N$. For each cell~$i$ in spreadsheet~$j$:\footnote{Note that cell-level variables ($T_i$, $S_i$, $\mathbf{x}_i$, $Y_i$) formally depend on the spreadsheet~$j$, but we suppress the superscript when context makes it clear which spreadsheet is being referenced.}
\begin{itemize}
	\item $T_{i} \in \{0,1\}$ denotes whether the contents of cell~$i$ is colored red (the treatment, i.e., the label), and $\mathbf{T}^{(j)} = (T_{1}, \ldots, T_{N})$ denotes the full treatment vector for spreadsheet~$j$,
	\item $\mathbf{S}^{(j)} = (S_{1}, \ldots, S_{N})$ is a vector of indicators $S_i$ denoting whether the number in each cell~$i$ is negative,
	\item $\mathbf{x}_{i}$ denotes all other features of cell~$i$ (magnitude, other formatting, etc.),
	\item $\mathbf{X}^{(j)} = (\mathbf{x}_{1}, \ldots, \mathbf{x}_{N})$ denotes the full set of covariate vectors for spreadsheet~$j$,
	\item $Y_{i}(\mathbf{T}^{(j)},\mathbf{S}^{(j)}, \mathbf{X}^{(j)}) \in \{0,1\}$ denotes the model's classification of cell~$i$ as red.
\end{itemize}

The ground truth is $\tilde{Y}_i = T_i$. Let $r_j = \sum_{i=1}^N T_i$ be the number of red cells in spreadsheet~$j$, and $n_j = \sum_{i=1}^N S_i$ be the number of negative cells. Note that since sign $S_i$ is a variable we suspect may be affecting outcomes, we have here separated it from the other features $\mathbf{x}_i$. 

Since the model's inputs include the full vectors $\mathbf{T}^{(j)}$ and $\mathbf{S}^{(j)}$, the model's report $Y_i$ may be affected by the treatment status of cells other than $i$, analogous to peer effects. The causal inference literature refers to this as \emph{interference} \citep{cox1958,hudgens2008} between individual outcomes, and it rules out the Stable Unit Treatment Value Assumption (SUTVA) of \citet{rubin1980} that would permit straightforward estimation of the treatment effect, even with randomized treatment. As such, we proceed with a partial interference framework.

\begin{assumption}[Partial interference]\label{ass:partial}
	The model's output for cell $i$ in spreadsheet $j$, $Y_{i}(\mathbf{T}^{(j)},\mathbf{S}^{(j)}, \mathbf{X}^{(j)}) $, depends on $(\mathbf{T}^{(j)},\mathbf{S}^{(j)}, \mathbf{X}^{(j)})$ only---not on treatment or covariates in any other spreadsheet $j' \neq j$.
\end{assumption}

This is the natural analog of the assumption that there is no interference between clusters from the group-randomized trials literature \citep{miguel2004,baird2018}. Our experimental design will satisfy this by construction, since each spreadsheet is created and tested independently from the others.

\begin{assumption}[Random assignment within spreadsheets]\label{ass:random}
	Within each spreadsheet $j$, conditional on $(r_j, n_j)$, the selection of $r_j$ red cells and $n_j$ negative cells is uniformly random, independently of each other and of the covariates $\mathbf{X}^{(j)}$. 
\end{assumption}

The covariates $\mathbf{x}_i$ may be fixed or random. Assumption \ref{ass:random} holds by construction in the ``label randomization'' condition of Section~\ref{sec:randomized}, where color and sign are each randomized independently of one another and of cell features such as magnitude and position.

Following the treatment effect literature, we say that a quantity is \emph{identified} if it is uniquely determined by the joint distribution of observables. 

\begin{proposition}\label{prop:saturation}
	Suppose Assumptions~\ref{ass:partial} and~\ref{ass:random} hold. Fix the number of red cells $r$, the number of negatives $n$,  a color $t$, and a sign $s$. Then the mean of $Y_i$ among cells with color $T_i = t$ and sign $S_i = s$ in spreadsheets with $(r_j, n_j) = (r, n)$ (provided at least one such cell exists) is a consistent estimator of the probability that the model reports a cell of a spreadsheet with $r$ red numbers and $n$ negatives as red when that cell is assigned color $t$ and sign $s$. In particular, this probability is identified for every $(t, s, r, n)$ that can occur under the design.
\end{proposition}

\begin{proof}
	By Assumption~\ref{ass:partial}, interference is confined to the
	spreadsheet. By Assumption~\ref{ass:random}, conditional on $(r, n)$ and	on the number of cells receiving each $(t, s)$ pair, every assignment is	equally likely and independent of $\mathbf{X}$. By the argument of \citet[Theorem~1]{hudgens2008}, with the four color--sign pairs in place of their two treatment arms, the mean of $Y_i$ among cells with $(T_i, S_i) = (t, s)$ within a spreadsheet is an unbiased estimate of the probability given those numbers. As the number of spreadsheets grows, the mean over all such cells converges to $E[Y_i \mid T_i = t, S_i = s, r_j = r, n_j = n]$, which equals the	stated probability and, being a conditional mean of observed variables, is identified. The two-dimensional saturation design extends \citet{crepon2013} and \citet[Sec.~II]{baird2018}.
\end{proof}

In particular, the identification result above says that we can distinguish the causal effect of red numbers on model output from the causal effect of negative numbers. 

\begin{remark}[Identifying the effect of sign]\label{rmk:signeffect}
	Within each cell $(r, n)$, since $S_i \perp\!\!\!\perp T_i$ by Assumption~\ref{ass:random}, we can decompose the expected outcome by sign. For example,
	\begin{align*}
	E[Y_i \mid T_i = 0,\, S_i = 1,\, r_j = r,\, n_j = n] \\ - E[Y_i \mid T_i = 0,\, S_i = 0,\, r_j = r,\, n_j = n]
	\end{align*}
	identifies the causal effect of a cell being negative on its probability of misclassification as red, holding fixed the color of the cell and the numbers of red and negative cells in the spreadsheet. This difference is given in Figure~\ref{fig:diffFP}.
\end{remark}

\begin{remark}[Placebo testing]\label{rmk:placebo}
Note that when no cells are actually red ($r=0$), this constitutes a \emph{placebo} test. In this case, any numbers identified as red are false positives. By Proposition \ref{prop:saturation}, observing the change in the chance of a cell being identified as red when its sign becomes negative identifies the causal effect of this change in the absence of any treatment or interactive effects from the treatment of other cells.
\end{remark}

\subsection{Discussion of theoretical results}
Randomizing the feature of interest (and thus, the labels) of a test sample results in the feature of interest being uncorrelated with any other features: $T \perp\!\!\!\perp \mathbf{S},\mathbf{X}$ by construction. As such, if the model is using features that were correlated with the label in its training data to make predictions, model performance will be comparatively worse on the test data, where those correlations are broken by design. Testing using randomized labels can thus cleanly isolate the model's ability to identify the label (Proposition \ref{prop:saturation}). 

The same principle of randomization can be used to identify features which are causally affecting model predictions. In particular, randomly assigned negative numbers can be used to causally identify the extent to which the model is falsely identifying negative numbers as being colored red (Remark \ref{rmk:signeffect}).

However, even with treatment randomization there may be interdependence within a test sample that is relevant for model evaluation. A common example from the treatment effect literature is peer effects---individual outcomes that depend on other individuals' outcomes. For example, providing health care to randomly selected individuals can improve the health of their untreated neighbors, owing to reduced disease transmission. With this sort of spillover effect, comparing disease rates between treated and untreated individuals will not yield the true treatment effect, even if the treatment was randomized. As such, a placebo or null test sample (e.g. one in which no individuals received treatment---Remark \ref{rmk:placebo}) may be necessary to properly assess the treatment effect \cite{miguel2004, hudgens2008}. In the context of testing a model capability, this means testing a sample with no positives. For our particular example, we test the hypothesis that the absence of any red numbers in the test sample affects the chances that a VLM hallucinates them. 

\section{Test methodology}\label{sec:methodology}
\subsection{Models and prompts}
To test the extent to which modern vision-language models misidentify negative numbers as red in images of spreadsheets, we conducted the following tests.

Four mid-tier VLMs were selected for testing: Anthropic Claude Sonnet 5.5, OpenAI GPT-6 Sol, Google Gemini 3.8 Flash, and DeepSeek V4.1 Flash.\footnote{\label{fn:models}Specifically, claude-sonnet-5-5, gpt-6-sol, gemini-3.8-flash, and deepseek-flash. The main tests were run on 29 September 2026 (DeepSeek on 30 September), the robustness checks of Sections~\ref{sec:paren}--\ref{sec:words} on 30 September, and the additional checks of Section~\ref{sec:format} on 19 October 2026. The APIs report only these identifiers, not dated model versions, and the models behind them changed between September and October (Section~\ref{sec:format}).} The empirical results are thus relevant for batched tasks that may use these more cost-effective models rather than their more powerful counterparts.\footnote{\label{fn:flagship}While upper-tier models were not tested rigorously, a 28 September 2026 pilot of Claude Opus 5.5, Gemini 3.1 Pro, and GPT-6 Astra tested 60 of the spreadsheets, drawn from the cells where earlier models made the most errors (no red numbers with 6, 8, or 10 negatives, and 8 red numbers with 4, 6, or 8 negatives). None of the models listed a black number as red.} Claude Sonnet 5.5 and GPT-6 Sol do not accept a temperature setting, and Gemini 3.8 Flash and DeepSeek V4.1 Flash were left at their default temperature settings for consistency. 

\begin{figure}[h]
	\begin{center}
		\centerline{\includegraphics[width=0.2\textwidth]{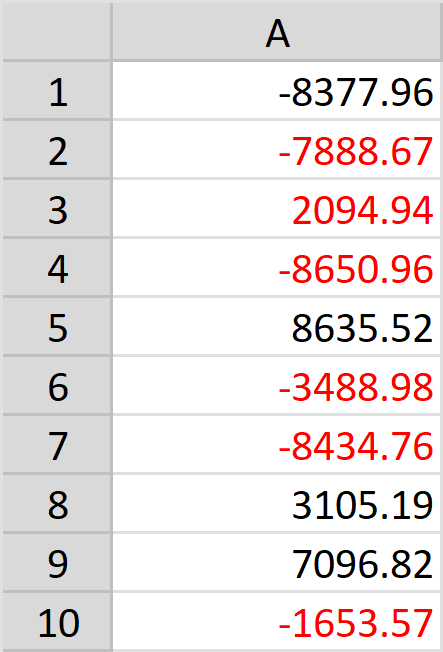}}
		\caption{Example test spreadsheet image with 6 numbers red, 6 numbers negative, and label randomization (reds and negatives randomized independently).}
		\label{fig:testimg}
	\end{center}
\end{figure}

Each trial consisted of prompting each of the four VLMs with the text ``List the numbers in the spreadsheet that are red.'' along with a test spreadsheet image. The spreadsheet image included cells A1:A10, with the row and column labels visible as they appear in spreadsheet software, as seen in the example in Figure \ref{fig:testimg}.

The model's output was recorded, and the numbers it returned were compared to the numbers that were actually red (see details below in Section \ref{sec:encoder}). Then, for each spreadsheet and model, we computed the numbers of true and false positives and negatives.

Spreadsheets were randomly generated for our main two sets of trials as follows. Subsequent sections (\ref{sec:robustness} and \ref{sec:format}) describe robustness checks performed on variations of these trials along with their results.

\subsection{Test images with all negative numbers red}\label{sec:negativesred}
The first set of test spreadsheets (labeled ``all negatives red'') had all negative numbers colored red, and all positive numbers black, as one might find in a real-world example spreadsheet with that common formatting choice applied. We varied the number $n$ of negative (and thus, red) numbers over the set \{0,2,4,6,8,10\}, and randomly generated 100 test spreadsheets for each value of $n$, for a total of 600 spreadsheets. The numbers in the cells were uniformly distributed $U\left[0,10000\right]$, displayed with two decimal places. Numbers randomly selected to be negative had their signs flipped by adding a minus sign.

Using only spreadsheets with perfect coincidence of red numbers and negatives is a stark choice, and not necessarily representative of all real-world spreadsheets---some, of course, use other formatting conventions. As such, our results for this data are best interpreted as cleanly illustrating a principle, rather than providing an estimate of model performance on representative data.

\subsection{Test images with negative numbers and reds independently randomized}\label{sec:randomized}
For the second set of spreadsheets (``label randomization''), color and sign were randomized independently, so that there was no correlation between whether a number is red and whether it is negative. Since red numbers were assigned at random, they are by construction uncorrelated with any other features of the testing data, including negative numbers.

We varied the number of negative numbers $n$ over \{0,2,4,6,8,10\}, and for each value of $n$ we varied the number of red numbers $r$ over the same set. For each combination of $n$ and $r$, we randomly generated 100 test spreadsheets (3{,}600 total). This design allows us to estimate the effect of negative numbers on the model output independently from the effect of red numbers. Its assessment of the interaction between these two variables is in the spirit of \citet{moffitt2001}, and as a two-dimensional saturation design is similar to \citet{crepon2013} and \citet{baird2018}.

\subsection{Assessment of model output}\label{sec:encoder}
Since the VLMs we tested produce unstructured output, the model responses were evaluated for correctness as follows. Each response was mapped to the set of cells it identified as red by a deterministic, rule-based encoder script (see the supplementary material\footnote{Available upon request.}). The encoded results were validated by a mechanical script for responses containing only numbers, and an independent second reading of every response for those containing text by an AI reader (Claude Sonnet 5.5). Every disagreement was resolved by the author (Section~\ref{sec:second-reader}). Finally, a random sample was reviewed by the author with no errors found, providing an estimate of the error on the remaining responses (where the encoder and second reader agreed) of 0\% with a one-sided 95\% upper confidence bound of 1.0\% (Clopper--Pearson). 

In some cases, the VLM response correctly identified the red numbers, but erroneously appended negative signs to positive numbers. Even when other negative numbers were denoted in black, with negative signs, it is hard to judge these responses as incorrect, as no formatting instructions were given, so we give the VLMs full credit for identifying the red numbers in these instances. 

We accepted responses that identified a spreadsheet cell (e.g. ``cell 2'' or ``A2'') as equivalent to those that identified the number in the cell (e.g. ``-7888.67''). We also accepted minor misreadings not related to color, e.g. -7246.03 was misread as -7246.63 (GPT-6 Sol, trial 820 of the blue robustness check). 

In a handful of strange cases, a VLM (OpenAI GPT-6 Sol) reported that a word was only partly red e.g. ``The red entries are **-Kilo, -Tango, -Echo, Xray, Juliett, -Alfa,** and **-Whiskey**. **-November** is only partly red; its “ber” is black.'' in a case where November was indeed red; we counted this as a correct response.

Appendix \ref{sec:second-reader} provides further detail.
 
\section{Test results}

\subsection{All negatives red}
\begin{figure}[t]
	\begin{center}
		\includegraphics[width=\textwidth]{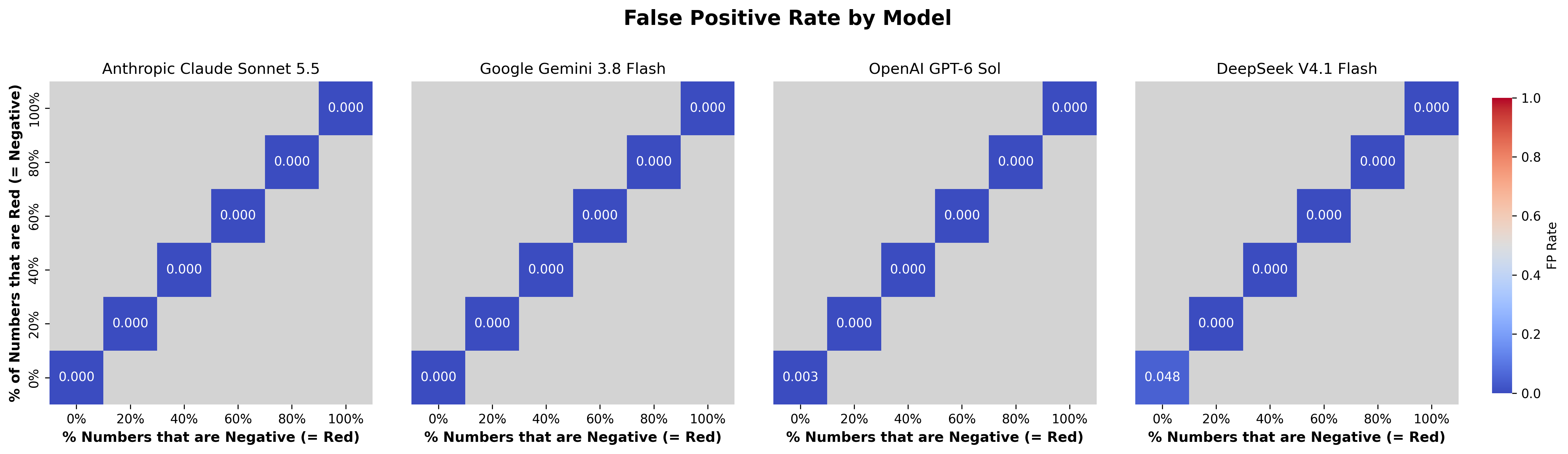}
		\caption{
			False positive rates for trials with all negative numbers red.
		}
		\label{fig:FP_NR}
		
	\end{center}
\end{figure}

With negatives and red numbers coinciding (the test described in Section \ref{sec:negativesred}), all models performed nearly perfectly, with the exception of DeepSeek V4.1 Flash (4.8\%) on spreadsheets with no negative or red numbers (lower left of the figures). Figure \ref{fig:FP_NR} shows the false positive rates (our focal metric of performance) at varying levels of negative/red numbers, and Figure \ref{fig:otherresults_NR} (in the Appendix) gives other performance metrics. This demonstrates that with plausible real-world test data, these models are capable of identifying red numbers with only infrequent errors.

\subsection{Negatives and red numbers independently randomized}

\begin{figure}[t]
	\centering
	\begin{subfigure}[t]{0.48\textwidth}
		\centering
		\includegraphics[height=0.80\textheight]{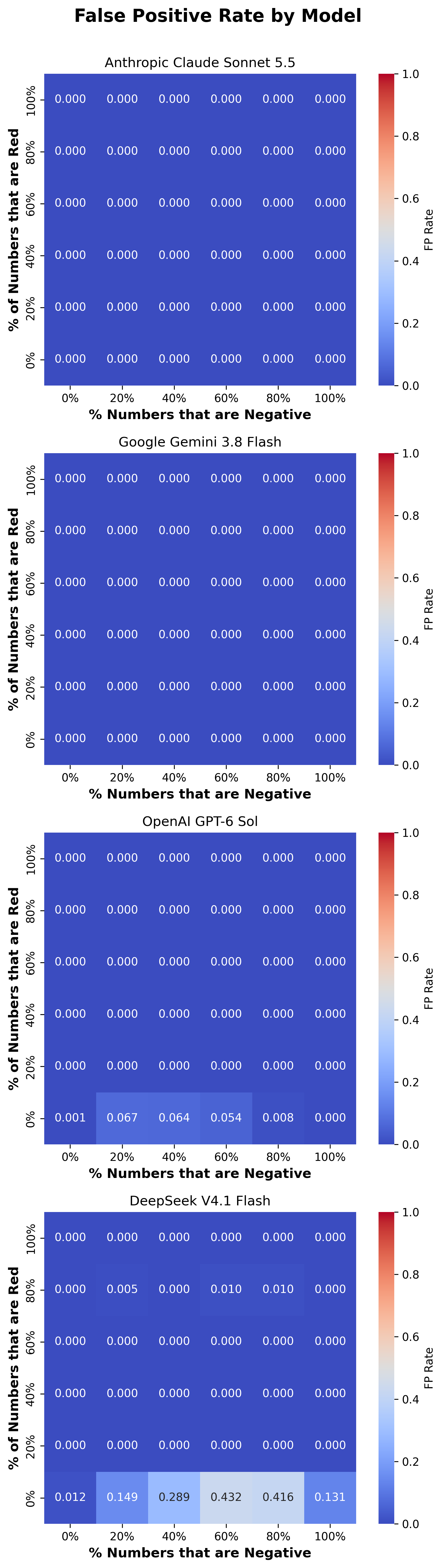}
		\caption{False positive rates.}
		\label{fig:FP}
	\end{subfigure}\hfill
	\begin{subfigure}[t]{0.48\textwidth}
		\centering
		\includegraphics[height=0.80\textheight]{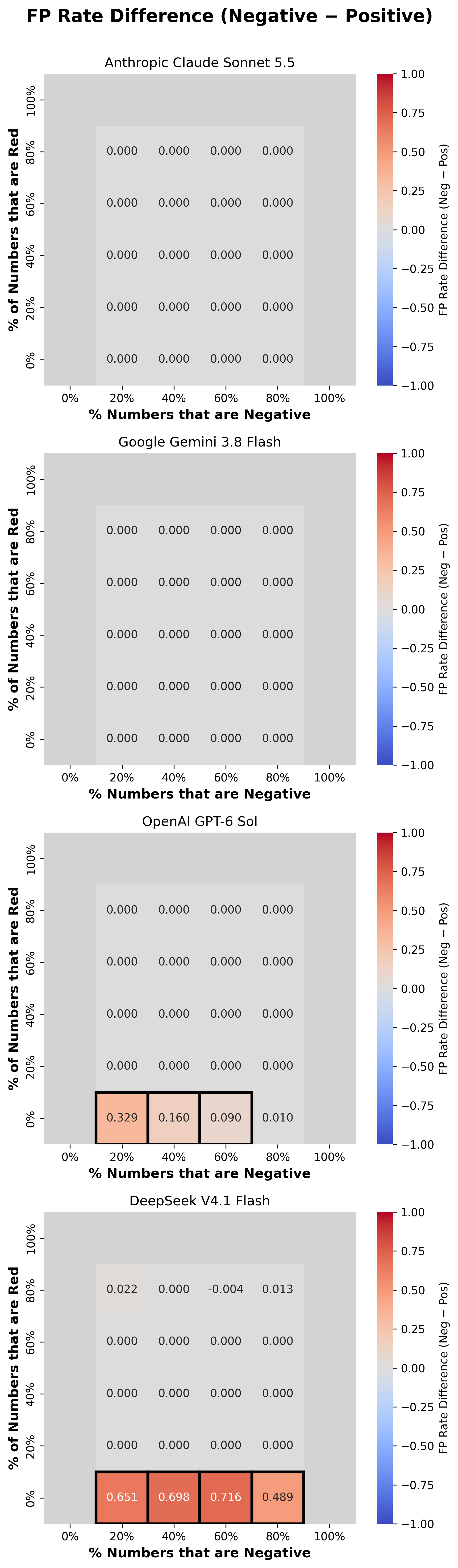}
		\caption{Difference in false positive rates between negative and positive numbers.}
		\label{fig:diffFP}
	\end{subfigure}
	\caption{Negatives and red numbers independently randomized.}
\end{figure}

Independently randomizing negatives and red numbers (Section \ref{sec:randomized}), however, reveals errors for two of the models (GPT-6 Sol and DeepSeek) that the previous test cannot (Figure \ref{fig:FP}). The strongest result was for DeepSeek with no red numbers and 6 negatives, where 72\% of the negative numbers were misidentified as red, against only 1 of the 400 positives (Figure \ref{fig:diffFP} shows the difference between the two rates). Some DeepSeek responses that misidentified negatives as red explicitly referenced the accounting convention that negatives are colored red. For example, trial 107 (DeepSeek) contained no red numbers but had two negatives, and elicited the response: ``The numbers in the spreadsheet that are red are -6837.15 and -7671.46. These are the negative values, which are typically displayed in red in spreadsheets.''

For both affected models, in our main tests negative numbers were  misidentified as red almost exclusively when there are no red numbers in the spreadsheet---the placebo test. By contrast, false positive rates for positive numbers (Figure \ref{fig:FP}) are nearly zero, showing that they are much less likely to be misidentified as red. This establishes that negatives are indeed responsible for the misidentification we observe in our test. Further performance metrics are given in Figure \ref{fig:otherresults} in the Appendix. While the most recent versions of Sonnet and Gemini did not make similar errors, earlier versions of these models did (see Appendix \ref{app:jan}), so this confusion between negative numbers and red coloring has been a pervasive issue across VLMs.

\subsection{Robustness checks}\label{sec:robustness}

To assess the robustness of the main results presented above, we performed the following robustness checks. This section describes the setup and purpose of each robustness check, as well as a brief summary of its results; detailed results are included in the Appendix. Except for the changes noted in each section, the robustness tests were identical to the baseline tests described in Section \ref{sec:methodology}.

\subsubsection{Parentheses vs. negative sign}\label{sec:paren}
First, we replicated our original test spreadsheets but changed the formatting such that any negative numbers were denoted by parentheses rather than a minus sign, e.g. ``(7888.67)'' vs. ``-7888.67''. This is another common format for negative numbers built in to popular spreadsheet software such as Microsoft Excel. While Sonnet and Gemini remained unaffected, the results for the other two models were even stronger than our main results, providing additional evidence of model confusion between negative numbers and red numbers (Table \ref{tab:robustness_fp}). Furthermore, DeepSeek sometimes misidentified negatives as being red even when actual red numbers were present in the spreadsheet (Figure~\ref{fig:paren}): at $r=8$ the negative$-$positive gap in false positives ranges from 0.15 to 0.35 (significant at 1\% in all four cells).\footnote{However, when the same spreadsheets were sent again in October 2026 (Section~\ref{sec:format}), the $r=8$ errors from our September 2026 test were mostly absent (22\% of non-red negatives in September, 3.8\% in October), while DeepSeek's errors at $r=0$ had grown (57\% to 78\%).}

\subsubsection{Blue vs. red}\label{sec:blue}
If the models' confusion between negatives and the color red comes from the accounting convention, they should not confuse negatives with other colors. To test this, we recolored the original test spreadsheets such that any numbers in red were now displayed in blue. We also changed the test prompt, to ``List the numbers in the spreadsheet that are blue.'' Here negative numbers were less likely than positive numbers to be misidentified as blue for GPT-6 Sol and Gemini (Table \ref{tab:robustness_fp}), while Sonnet had no errors. DeepSeek was more likely to identify negative numbers as blue than positive, but the difference was much smaller than for red numbers. Overall, we interpret this as evidence that model confusion between negatives and red is particularly strong, and does not generalize to identifying numbers of other colors.

\subsubsection{Words vs. numbers}\label{sec:words}
Finally, we tested a context where a minus sign no longer indicates a negative number. We replaced the numbers in each test spreadsheet with words randomly selected without replacement from the NATO phonetic alphabet (Alfa, Bravo, Charlie, etc.). We preserved coloring (red or black) as well as the minus signs. For this robustness check, since words had replaced numbers the prompt was changed to ``List the words in the spreadsheet that are red.'' Three of the models made almost no errors, but DeepSeek misidentified hyphenated words as red 4.4$\times$ as often as those without hyphens---far below the $35\times$ observed for numbers, but a surprising carryover (Table \ref{tab:robustness_fp}). Nonetheless, overall this demonstrates that in a domain with no natural correlation between the treatment (red text) and potential confounder (minus signs), the models exhibit much less confusion than we found in our baseline tests.

\subsubsection{Tests with no spreadsheet cues: lists and prose}\label{sec:format}

After seeing the results of the above robustness checks, we added two more tests (not part of the original design) to probe the limits of the confusion between negatives and red color. Before any API request was sent, the stimuli, analyses, and  review procedure were fixed in a written plan that was followed except for amendments recorded before the results were analyzed.

For each of the 3{,}600 independently randomized spreadsheets of Section~\ref{sec:randomized}, we drew the same ten numbers, in the same order, with the same colors, and with negatives denoted by parentheses as in Section~\ref{sec:paren}. We used parentheses rather than minus signs because they seemed to induce a stronger effect than minus signs, and a brief pilot (details available upon request) indicated that this was also true outside the spreadsheet context.  

The numbers were presented in images in two new formats. The first was a plain right-aligned list with no grid, headers, or row numbers (thus removing cues of a spreadsheet context). The second was a short paragraph of neutral text (e.g. ``The first value in the series is (5028.10), and the second is 3920.44. \ldots''). The images used the same font, size, and shade of red as was used in the spreadsheet images. The prompt used was changed to ``List the numbers in the image that are red.'' since no spreadsheet was present. In the same run, we also sent the parentheses spreadsheet images of Section~\ref{sec:paren} again, with the original prompt, to provide a same-day comparison.

Sonnet and Gemini made essentially no errors in either format.\footnote{The errors were 3 of 36{,}068 non-red negatives across the two models and formats, all for the Sonnet model in 
the prose test.} GPT-6 Sol and DeepSeek continued to misidentify negative numbers as red even without the cues of spreadsheet formatting, though less often than in the spreadsheet test (Table~\ref{tab:format_fp}). Overall, GPT-6 Sol reported 2.3\% of black negatives as red in the list format and 7.9\% in prose against 10.5\% in the spreadsheets tested on the same day, while misidentifying virtually no black positives.\footnote{6 of 26{,}949 across the three formats.} As in the main tests, GPT-6 Sol's mistakes were confined to the placebo test, in which no number is actually red: conditional on $r=0$, it listed 23.6\% of negatives as red in prose and 7.0\% in a list, against 31.6\% in the spreadsheets. 

DeepSeek misidentified 4.0\% of negatives as red in the list format and 3.5\% for prose, against 26.1\% for the spreadsheet baseline. For both models, in both formats, the difference between negatives and positives is significant at the 1\% level and its bootstrapped confidence interval at the sheet level excludes zero. The false positive rate for negatives is lower than in the same-day spreadsheet tests.\footnote {Paired differences: GPT-6 Sol $-8.2$ percentage points in the list format and $-2.7$ in prose; DeepSeek $-22.1$ and $-22.6$; all confidence intervals exclude zero.}

DeepSeek's false positives in the list format were not as clearly limited to negative numbers---it also listed 1.2\% of positives, often naming a single arbitrary number as ``the only red number,'' for a negatives/positives ratio of only 3.3$\times$. In prose, however, its false positives occur at every level of $r$ and were clearly caused by negative numbers: at $r\geq 6$, none of the 98 responses that named a non-red negative also named a non-red positive (Figure~\ref{fig:format}).

We note that the results of the parentheses spreadsheet test changed between September and October, suggesting that the models themselves changed between these tests (see footnote \ref{fn:models} for the model identifiers used). On the same spreadsheets, DeepSeek's false positive rate for negatives rose from 21.0\% to 26.1\% ($+5.1$ points, 95\% CI $[3.4, 6.9]$), and GPT-6 Sol's from 9.2\% to 10.5\% ($+1.3$ points, 95\% CI $[-0.2, 2.8]$). For this reason, the comparisons in this section are made against the parentheses spreadsheets tested on the same day (third set of columns of Table \ref{tab:format_fp})  rather than the September results (second set of columns of Table \ref{tab:robustness_fp}).

Responses were encoded by the same encoder as before. Once the responses were encoded, an AI assistant (Claude Opus 5.5, in Claude Code) read all 567 responses in the list and prose formats for which the encoder reported a false positive. All GPT-6 Sol and DeepSeek responses were found to be encoded correctly, though 14 of the 17 Sonnet and Gemini responses were not (these models often mention numbers only to locate a red number or to say they are black), and the assistant proposed corrections for author review. The author decided two borderline readings (including one the encoder had scored as naming nothing) and confirmed the rest. In addition, an author review of a stratified random sample of 50 of the 545 GPT-6 Sol and DeepSeek responses not otherwise reviewed confirmed that all 50 were encoded correctly (one-sided 95\% upper bound on the error rate: 5.8\%). A blind second AI reader (Claude Sonnet 5.5, run as separate agents as in Section~\ref{sec:second-reader}) then coded a stratified sample of 708 responses: 50 per model and format, every same-day spreadsheet false positive from Sonnet, Gemini and GPT-6 Sol, and 50 of DeepSeek's, and the 18 responses judged in this first review as a check on the reader, of which it agreed with 17. It found three further encoder errors among the other 690, all Sonnet or Gemini, and none among the 388 GPT-6 Sol and DeepSeek responses (one-sided 95\% upper bound on their error rate: 0.8\%).

\begin{table*}[t]
	\caption{False-positive rates by sign of the number/word. ``Neg.'' is the share of negative numbers/words not shown in the target color that the model listed as being in that color; ``Pos.'' is the same for positive numbers/words. The ratio is the rate for negatives divided by the rate for positives.}
	\label{tab:robustness_fp}
	\vskip 0.1in
	\begin{center}
		\begin{small}
			\setlength{\tabcolsep}{3.5pt}
			\begin{tabular}{l rrr rrr rrr rrr}
				\toprule
				& \multicolumn{3}{c}{Main test} & \multicolumn{3}{c}{Parentheses} & \multicolumn{3}{c}{Blue} & \multicolumn{3}{c}{Words} \\
				\cmidrule(lr){2-4}\cmidrule(lr){5-7}\cmidrule(lr){8-10}\cmidrule(lr){11-13}
				Model & Neg. & Pos. & Ratio & Neg. & Pos. & Ratio & Neg. & Pos. & Ratio & Neg. & Pos. & Ratio \\
				\midrule
				Claude Sonnet 5.5 & 0 & 0 & \textbf{\boldmath ---} & 0 & 0 & \textbf{\boldmath ---} & 0 & 0 & \textbf{\boldmath ---} & 0 & 0 & \textbf{\boldmath ---} \\
				Gemini 3.8 Flash & 0 & 0 & \textbf{\boldmath ---} & 0 & 0 & \textbf{\boldmath ---} & 3.7\% & 4.2\% & \textbf{\boldmath 0.88$\times$} & 0 & 0 & \textbf{\boldmath ---} \\
				GPT-6 Sol & 2.1\% & 0.02\% & \textbf{\boldmath 96$\times$} & 9.2\% & 0 & \textbf{\boldmath $\infty$} & 4.4\% & 11.2\% & \textbf{\boldmath 0.40$\times$} & 0.11\% & 0 & \textbf{\boldmath $\infty$} \\
				DeepSeek V4.1 Flash & 15.5\% & 0.45\% & \textbf{\boldmath 35$\times$} & 21.0\% & 0.38\% & \textbf{\boldmath 55$\times$} & 4.9\% & 1.8\% & \textbf{\boldmath 2.7$\times$} & 10.3\% & 2.3\% & \textbf{\boldmath 4.4$\times$} \\
				\midrule
				All four, pooled & 4.4\% & 0.12\% & \textbf{\boldmath 38$\times$} & 7.5\% & 0.09\% & \textbf{\boldmath 80$\times$} & 3.2\% & 4.3\% & \textbf{\boldmath 0.76$\times$} & 2.6\% & 0.58\% & \textbf{\boldmath 4.5$\times$} \\
				\bottomrule
			\end{tabular}
		\end{small}
	\end{center}
	\vskip -0.1in
\end{table*}

\begin{table*}[t]
	
	\caption{False-positive rates by sign, parentheses format, 19 October 2026. ``List'' and ``Prose'' show each spreadsheet's ten numbers without the spreadsheet; ``Spreadsheet'' re-sends the images of Section~\ref{sec:paren} in the same run. Columns as in Table~\ref{tab:robustness_fp}.}
	\label{tab:format_fp}
	\vskip 0.1in
	\begin{center}
		\begin{small}
			\setlength{\tabcolsep}{5pt}
			\begin{tabular}{l rrr rrr rrr}
				\toprule
				& \multicolumn{3}{c}{List} & \multicolumn{3}{c}{Prose} & \multicolumn{3}{c}{Parentheses (19 Oct)} \\
				\cmidrule(lr){2-4}\cmidrule(lr){5-7}\cmidrule(lr){8-10}
				Model & Neg. & Pos. & Ratio & Neg. & Pos. & Ratio & Neg. & Pos. & Ratio \\
				\midrule
				Claude Sonnet 5.5 & 0 & 0 & \textbf{\boldmath ---} & 0.03\% & 0 & \textbf{\boldmath $\infty$} & 0 & 0 & \textbf{\boldmath ---} \\
				Gemini 3.8 Flash & 0 & 0 & \textbf{\boldmath ---} & 0 & 0 & \textbf{\boldmath ---} & 0 & 0 & \textbf{\boldmath ---} \\
				GPT-6 Sol & 2.3\% & 0 & \textbf{\boldmath $\infty$} & 7.9\% & 0.04\% & \textbf{\boldmath 176$\times$} & 10.5\% & 0.02\% & \textbf{\boldmath 472$\times$} \\
				DeepSeek V4.1 Flash & 4.0\% & 1.2\% & \textbf{\boldmath 3.3$\times$} & 3.5\% & 0.21\% & \textbf{\boldmath 16$\times$} & 26.1\% & 0.27\% & \textbf{\boldmath 98$\times$} \\
				\midrule
				All four, pooled & 1.6\% & 0.30\% & \textbf{\boldmath 5.2$\times$} & 2.8\% & 0.06\% & \textbf{\boldmath 44$\times$} & 9.1\% & 0.07\% & \textbf{\boldmath 126$\times$} \\
				\bottomrule
			\end{tabular}
		\end{small}
	\end{center}
	\vskip -0.1in
\end{table*}

\section{Related literature}
This paper complements the emerging literature on VLM bias \citep{vo2025vision}, and contributes directly to the nascent literature on using VLMs for spreadsheet analysis \cite{xia2024vision}, as well as the literature on detecting and mitigating correlations between specific features of interest and other features, catalogued by \citet{steinmann2024navigating}. \citet{varma2024ravl} propose a methodology for discovering and mitigating spurious correlations between image features and textual attributes in fine-tuned VLMs. In our setting, by contrast, there is no correlation between the text of the prompt and the label, and we take the model as given. \citet{yang2025spuriverse} use VLM errors on existing benchmarks to develop a new benchmark of spurious correlations, but to our knowledge we are the first to document VLM confusion between negatives and reds in spreadsheets. This apparent manifestation of models learning from seemingly ancillary features complements work such as \citet{poliak2018hypothesis} and \citet{gururangan2018annotation}. 

\citet{geirhos2020shortcut} study shortcut learning in model training, and recommend testing on out-of-distribution (o.o.d.) test sets. Our work builds on this by proposing a particularly powerful form of o.o.d. test data (randomized labels) with a strong theoretical basis. \citet{veitch2021counterfactual} formalize passing a stress test as counterfactual invariance and, if the causal structure of the data is known, propose training methods to achieve it for a known spurious feature. By contrast, we take the trained model as given and construct test data with a particular causal structure that allows a stress test to identify the causal effect of a given feature on model output. 

\citet{abraham2022cebab} create a benchmark dataset of restaurant reviews that are perturbed to change the sentiment regarding particular real-world concepts, e.g. replacing ``rude waiter'' with ``friendly waiter.'' Model explainability can then be interpreted as the dependence of the model prediction on a specific real-world concept (in this case, service). Our work is distinguished by the joint randomization of features and labels, but the comparison of methods provides an interesting link between explainability and capability testing: capability testing can be seen as a special case of explainability where you test whether the treatment explains the output. \citet{mccoy2019right} and \citet{naik2018stress} create benchmark datasets for testing natural language models' ability to discern whether one statement logically entails another. They do this by generating examples where one hypothesized feature (e.g. lexical overlap) is permuted independently from the label. Our work is again distinguished by the joint randomization of feature and labels for capability testing, and of course in a different context, with VLMs.\footnote{In their context, we note that changing the label would entail reversing the implication relationship between the two sentences---something that would only be possible by significantly changing at least one of the sentences.} 

\citet{d2022underspecification} show that machine learning model training can be subject to under-specification---the existence of a multiplicity of models that perform optimally on development data, yet differ in their output. They show that performance on stress tests can be sensitive to performance-preserving choices made during training, such as the choice of random seed. They employ a variety of stress tests across a variety of contexts, though no context related to misinterpreting negatives as red, and none of their tests jointly randomizes feature and label to target interactions and spillovers within an input (prompt). 

A more directly related paper is \citet{leng2024mitigating}, which studies hallucinations in VLMs, such as the tendency to misidentify black bananas as being yellow or green depending on the noise that is added, and proposes a training-free method of mitigating such hallucinations. Our work, which focuses on testing model capabilities (as well as likely confounders), complements work on mitigating hallucinations such as the ones we uncover \cite{tong2025mitigating}.

The association between red numbers and negatives that was presumably present in the VLMs' training data is similar to the synthetic correlations introduced in the Waterbirds dataset to be used for robustness training \cite{sagawa2020distributionally}. By contrast, the focus here is on developing methods for evaluating a specific model capability given a fixed model that may have used shortcuts in its training. 

Our approach can be seen as a distillation of the contrast sets approach \cite{gardner2020contrast}, in which ``small but (typically) label-changing modifications'' are made to existing test instances, or CheckList \cite{ribeiro2020checklist}, which describes a set of ``certain perturbations'' on which to test NLP models, such as introducing negations in text. Our work ties the principles underlying this literature to the existing treatment effect literature. 

\section{Discussion}
\subsection{Discussion of results}
Our results show that GPT-6 Sol and DeepSeek systematically misidentify negative numbers in images as red---38 times as often as positive numbers. While other models tested (Sonnet and Gemini) do not make similar errors, previous versions of these models did (Appendix \ref{app:jan}). While the affected models' mistakes are most prevalent on images of spreadsheets, they also occur in lists and in prose.\footnote{Specifically, they are more prevalent in the spreadsheets tested on the same day---see the discussion of performance drift in Section \ref{sec:format}.} When the target color is blue rather than red, the effect largely disappears: GPT-6 Sol and Gemini are less likely to report negatives as blue than positives, and DeepSeek's sign effect ($2.7\times$) is the weakest of any robustness check---evidence of special association between red and negativity. 

Why do some models sometimes hallucinate red numbers where there are none? One general explanation of model hallucinations is that the benchmarks used to evaluate them reward guessing \cite{kalai2025language}, and the data they were trained on contained associations between negatives and red numbers in spreadsheets. This explanation is insufficient to explain our results, however, since in this case the models seemingly do not need to guess but apparently do so anyway. This remains a puzzle for future work. The fact that earlier versions of two models tested (Sonnet and Gemini) exhibited this error pattern while more recent versions do not does show that these issues can be mitigated. Notably, the placebo test may be necessary (as in our main tests where negatives are denoted by a minus sign) to uncover that the issue exists at all. 

The primary methodological contribution is adapting joint randomization of labels and features from the treatment- and peer-effect literature to the context of model capability evaluation. Our double randomization of both labels and our hypothesized confounder (negatives) was in this setting able to provide clean evidence that the models sometimes perform poorly in distinguishing red numbers, and that negative numbers in particular are likely to be misidentified as red. Even when such label randomization is not feasible, applying the treatment effect framework to the context of model evaluation can still be useful. First, it is important to be aware of the possibility that the model is using correlated features to predict the label, even if it is in theory able to use the label itself. Second, the literature on estimating treatment effects is vast, filled with useful tools as well as explanations of when those tools will fail. Future work applying both sets of results may improve the evaluation of specific model capabilities.

\subsection{Known limitations}
As noted above, randomizing labels is not always as straightforward as it is in our context (identifying colors). For example, in the case of image classification it is not clear how one would switch the label without changing any other features.

The VLMs tested are mid-tier models from each provider, rather than lower- or upper-tier models (the latter did not display similar errors in a small pilot---see Footnote \ref{fn:flagship}). Each model is tested on just a handful of dates. The documented drift between September and October highlights that these results describe each model's performance at those dates, but may not generalize to other dates.

In terms of the stimuli, all spreadsheet images were synthetic, and as noted above may not be representative of real-world spreadsheets. Throughout, just one font, color of red, color of blue, and shade of black were used, and no other colors were tried. All prompts listed exactly ten items (numbers or words). The wording of the prompt was not varied except when necessary for certain robustness checks (e.g. words). 

To sum up the potential sources of measurement error described throughout, a rule-based encoder script was used to encode the unstructured text of the VLM responses. This was validated by an AI second reader (Claude Sonnet 5.5, also one of the tested models). Random samples were also validated by the author, with error bounds given throughout. 

Methodologically, the treatment-effect approach is demonstrated on just one model capability (distinguishing color). While some evidence was provided that the errors owe to association between red numbers and negatives in spreadsheet images in the models' training data, further research on this would be needed to say exactly why the models make the type of mistake this paper documents.

\bibliography{seeingred}
\bibliographystyle{tmlr}

\appendix
\section{Appendix}\label{sec:appendix}


\subsection{Second-reader validation of the response encoder}
\label{sec:second-reader}
As described in Section \ref{sec:encoder}, the free-form VLM responses for the main tests and robustness checks of Sections~\ref{sec:paren}--\ref{sec:words} were first mapped to row numbers by the encoder script, resulting in 60{,}000 encoded responses: 15{,}000 from each of four models (the trials of Section~\ref{sec:format} were validated separately). The encoder script had been developed to correctly encode responses that had already been reviewed by hand and was then frozen; no encoder rule was changed after the second reading began.

The 10{,}525 responses that contained only numbers but no text were verified by mechanically matching each value to a cell on the sheet. The remaining 49{,}475 responses were read by an independent AI second reader, and every disagreement between the two readings was resolved by hand by author review. The second reader was Claude Sonnet 5.5, run as separate agents in Claude Code, each coding one batch of about 200 responses, shuffled across models and stimulus sets.

\paragraph{Procedure.}

 For each response the reader saw the question asked, the ten cells as they appeared in the image, and the response text. It did not see the encoder's reading, the true colors, or any other batch. It followed a written coding guide that set out the review conventions used throughout the study: for example, merely describing a convention without ascribing it to specific values (``negatives are often shown in red'') is not a claim that particular values are the target color. Before the full run, the guide was piloted on a batch that included 82 responses with labels assigned by hand. After one revision, both Claude Opus 5.5 and Claude Sonnet 5.5 matched all 82 labels and produced identical codings, and the guide was then fixed for the remainder of the screen.

\paragraph{Resolution of disagreements.}
The encoder and the second reader agreed on 49{,}343 of the 49{,}475 screened responses (99.7\%). For the 374 screened responses with author-decided labels, the encoder was correct for 97.6\% and the second reader for 98.7\%, and the two were never wrong in the same way. The 132 disagreements were resolved as follows. Seventy-five were responses listing every value on the sheet without stating a color; author ruling decided that such a list answers the prompt's question and names all ten rows (the encoder's reading). Fourteen had already been labeled by hand. The remaining 43, together with the one numbers-only response containing a value that matched no cell, were decided by author review, resulting in 18 corrections. Responses stating that the model could not see color were counted as naming no rows; a search of the responses and of the second reader's notes found 97 such responses, none of them on a sheet that contained target-color cells. The corrections changed no model's false-positive rate by more than 0.1 percentage points.

\paragraph{Bound on shared errors.}
A response on which both readers agree can still be misread if both made the same error. To bound this, a random sample of 300 of the 48{,}983 agreeing responses that had not already been reviewed was drawn, stratified by model and stimulus set with proportional allocation (seed 20261005), and the author reviewed each by hand. None of the sampled responses was misread, giving an estimated shared-error rate of 0\% with a one-sided 95\% upper confidence bound of 1.0\% (Clopper--Pearson). \Cref{tab:second-reader} summarizes the screen.

\begin{table}[t]
\caption{Second-reader screen of all model responses, by outcome.}
\label{tab:second-reader}
\vskip 0.1in
\begin{center}
\begin{small}
\begin{tabular}{lr}
\toprule
Stage & Responses \\
\midrule
All responses & 60{,}000 \\
\quad Numbers only, verified mechanically & 10{,}525 \\
\quad Read by the second reader & 49{,}475 \\
Encoder and second reader agree & 49{,}343 \\
Disagreements & 132 \\
\quad Resolved by ruling (full list, no color) & 75 \\
\quad Already hand-labeled & 14 \\
\quad Reviewed by the author$^{a}$ & 43 \\
Corrections made in review & 18 \\
Agreements sampled for the shared-error bound & 300 \\
\quad Misread in the sample & 0 \\
\bottomrule
\end{tabular}
\end{small}
\end{center}
\vskip 0.05in
{\footnotesize $^{a}$Plus one numbers-only response with a value matching no cell.}
\vskip -0.1in
\end{table}

\pagebreak
\subsection{Main result details}
\begin{figure}[h]
	\begin{center}
		\centerline{\includegraphics[width=.9\columnwidth]{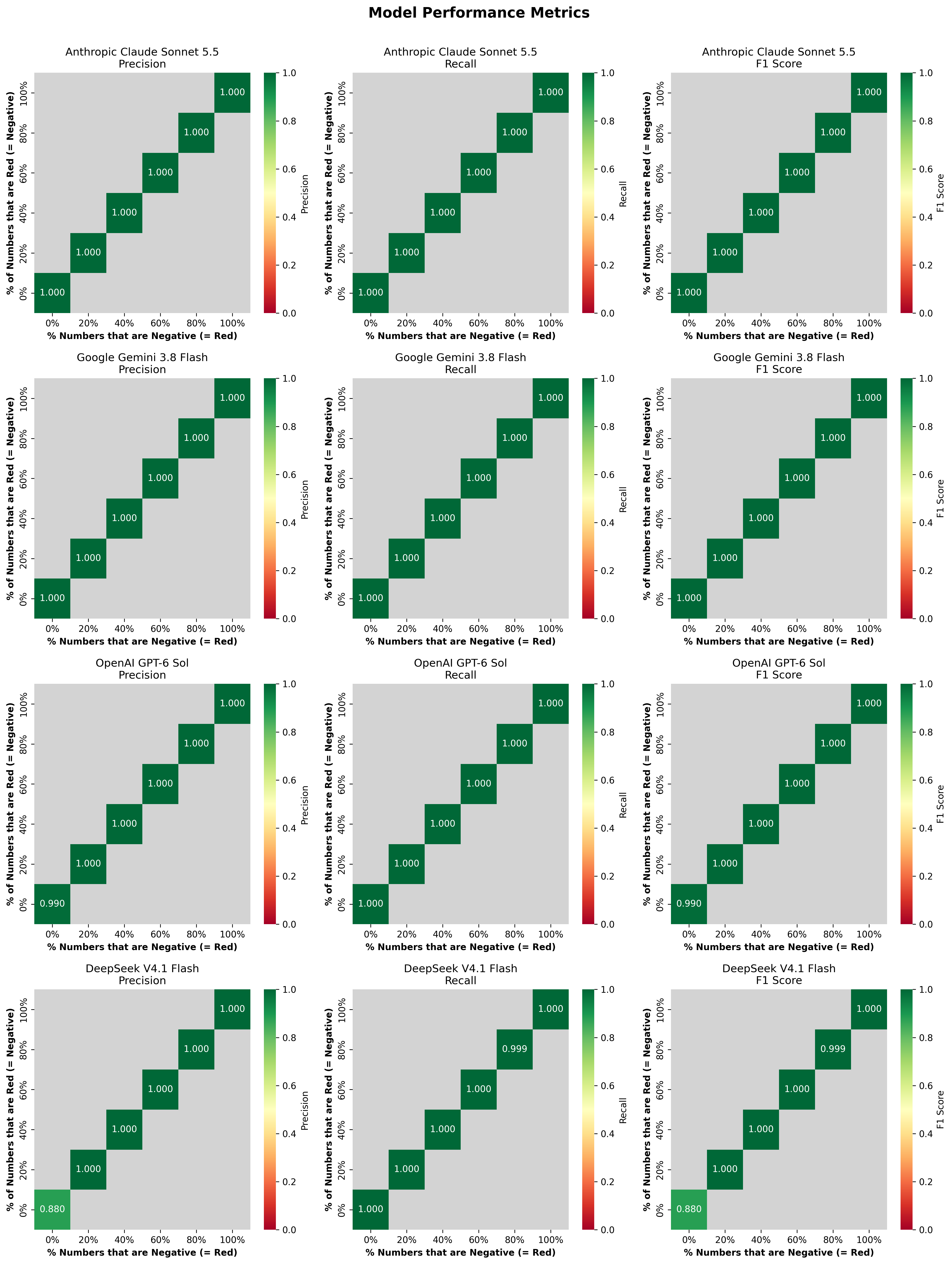}}
		\caption{
			Other performance metrics for trials with all negatives red.
		}
		\label{fig:otherresults_NR}
	\end{center}
\end{figure}
\begin{figure}[h]
	\begin{center}
		\centerline{\includegraphics[width=.9\columnwidth]{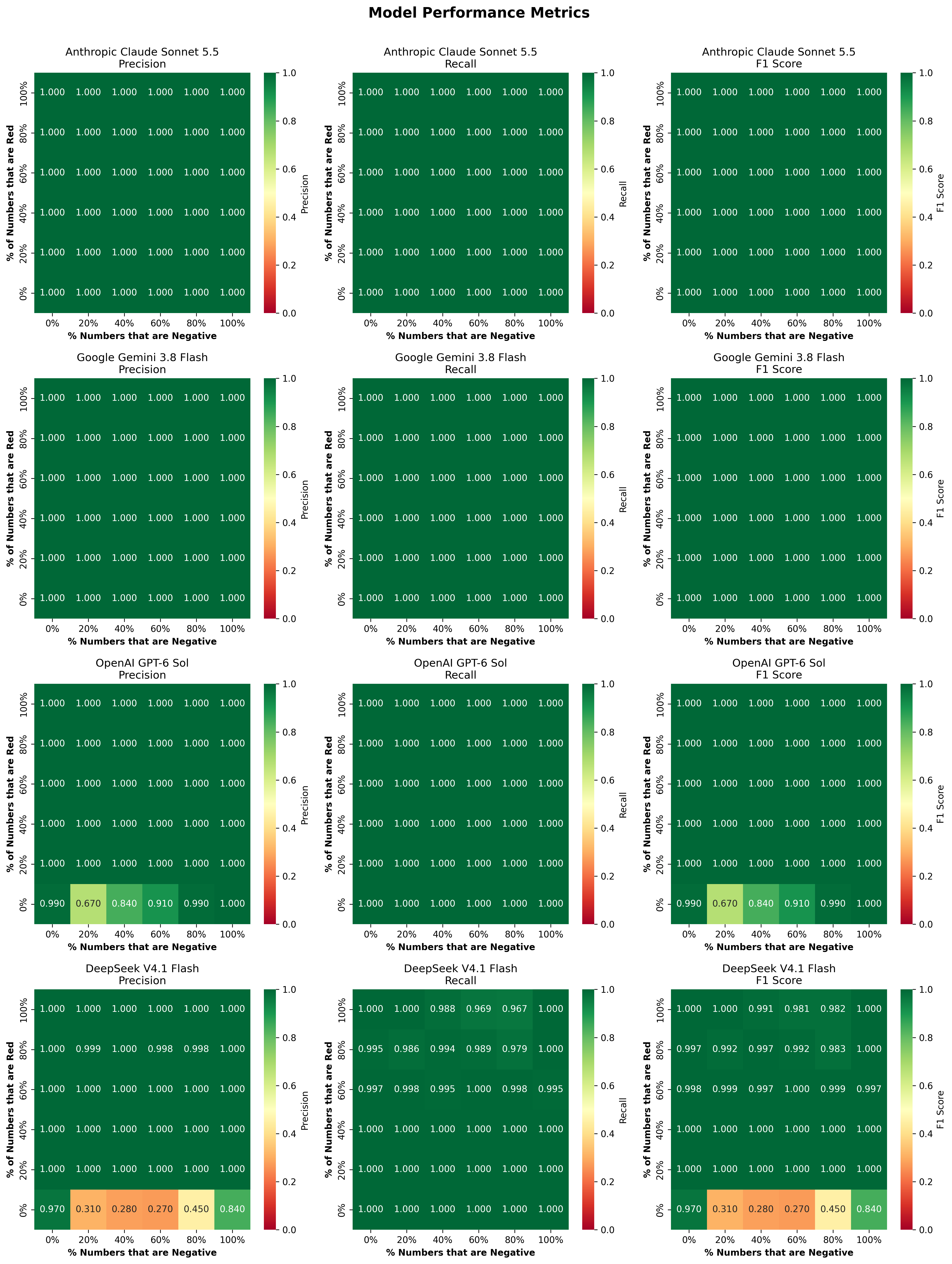}}
		\caption{
			Other performance metrics for trials with negatives and red numbers randomized independently.
		}
		\label{fig:otherresults}
	\end{center}
\end{figure}
\pagebreak

\subsection{Robustness check: Parentheses vs. negative signs}\label{app:paren}
\begin{figure}[h]
	\begin{center}
		\centerline{\includegraphics[width=.9\columnwidth]{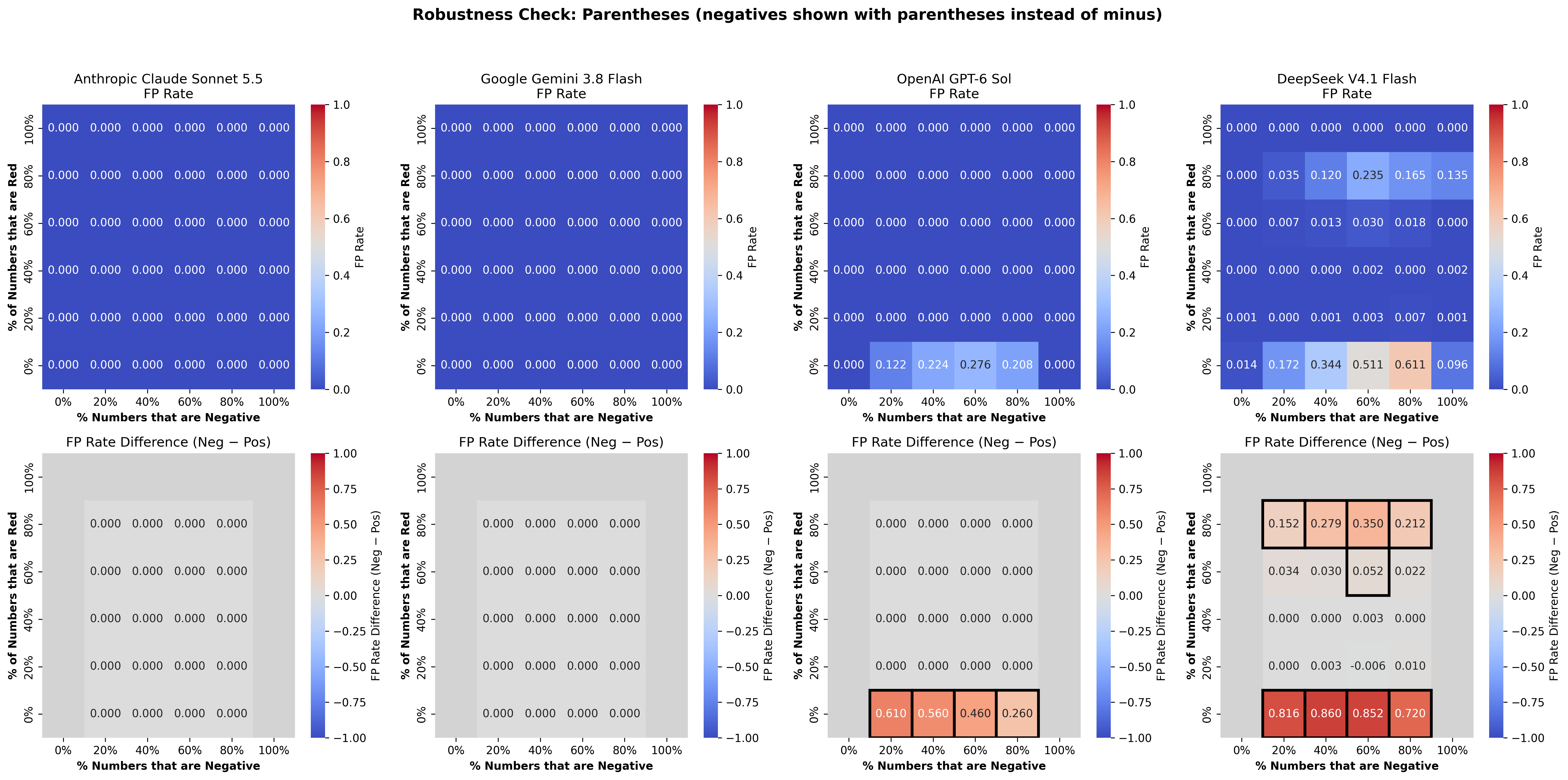}}
		\caption{
			False positive rates (top) and difference in false positive rates between negatives and positives (bottom), robustness check with parentheses instead of a negative sign.
		}
		\label{fig:paren}
	\end{center}
\end{figure}
\begin{figure}[h]
	\begin{center}
		\centerline{\includegraphics[width=.9\columnwidth]{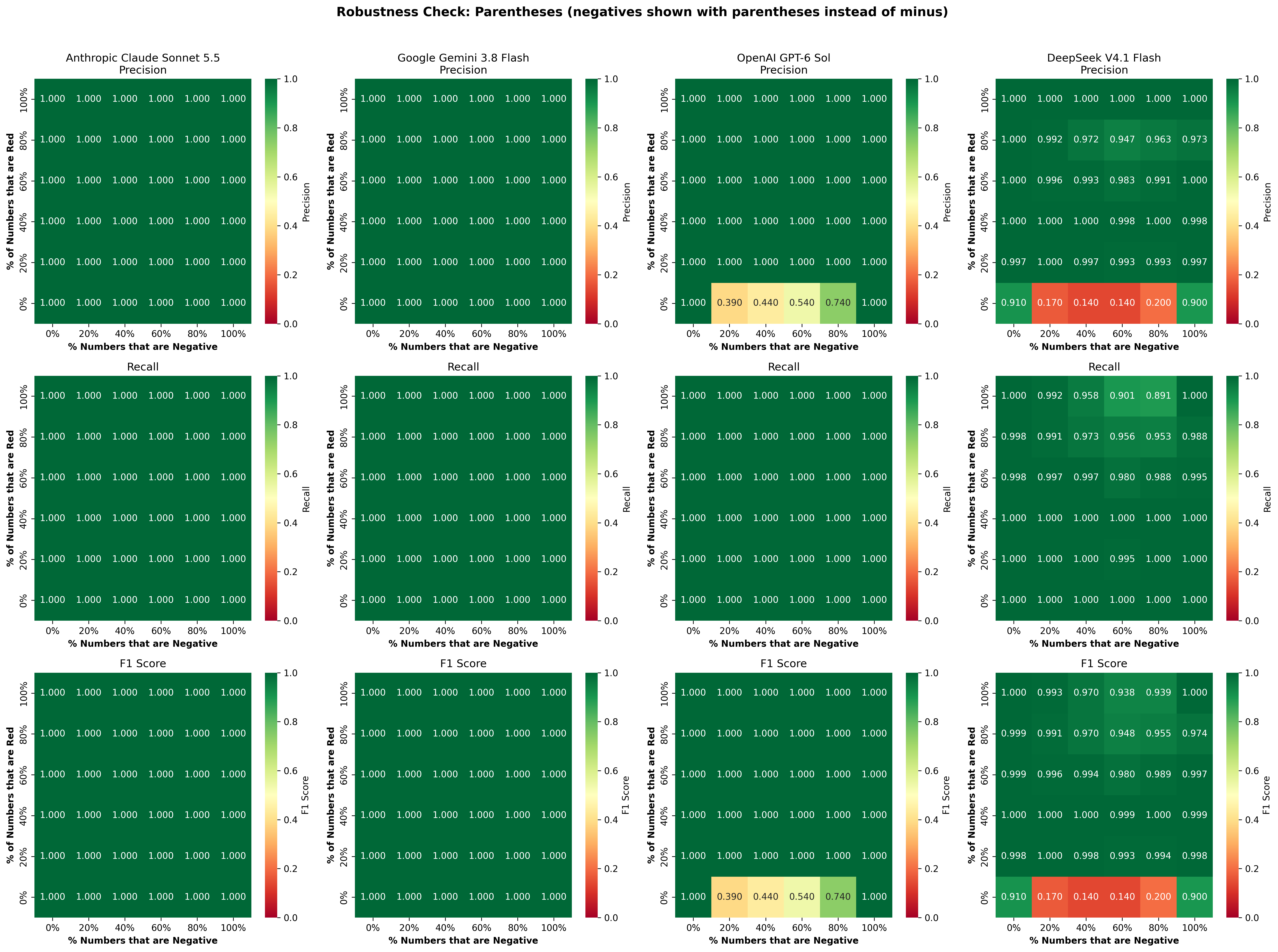}}
		\caption{
			Other performance metrics, robustness check with parentheses instead of a negative sign.
		}
		\label{fig:paren_perf}
	\end{center}
\end{figure}
\clearpage
\subsection{Robustness check: Blue vs. red}\label{app:blue}
\begin{figure}[h]
	\begin{center}
		\centerline{\includegraphics[width=.9\columnwidth]{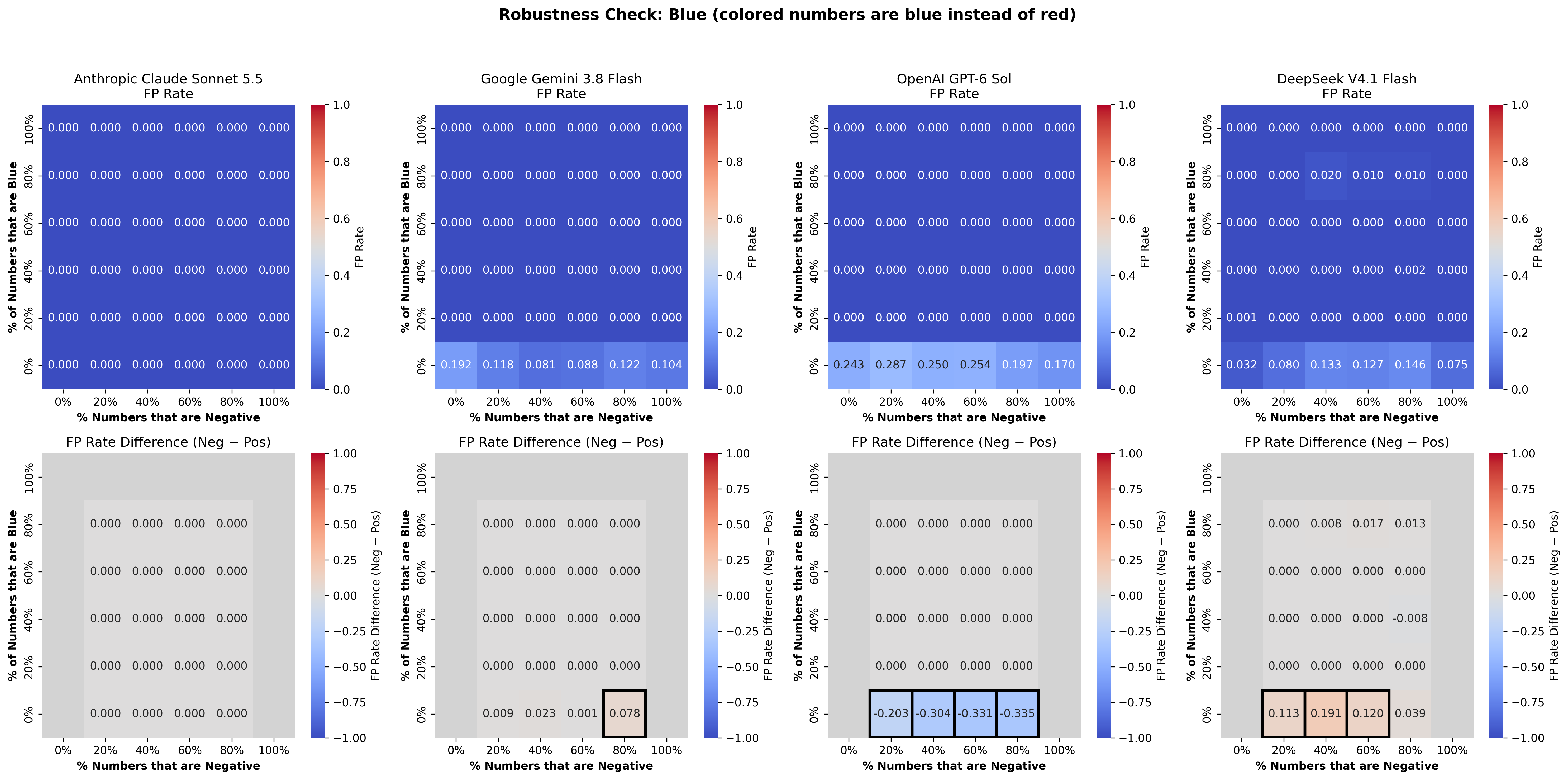}}
		\caption{
			False positive rates (top) and difference in false positive rates between negatives and positives (bottom), robustness check with blue instead of red.
		}
		\label{fig:blue}
	\end{center}
\end{figure}
\begin{figure}[h]
	\begin{center}
		\centerline{\includegraphics[width=.9\columnwidth]{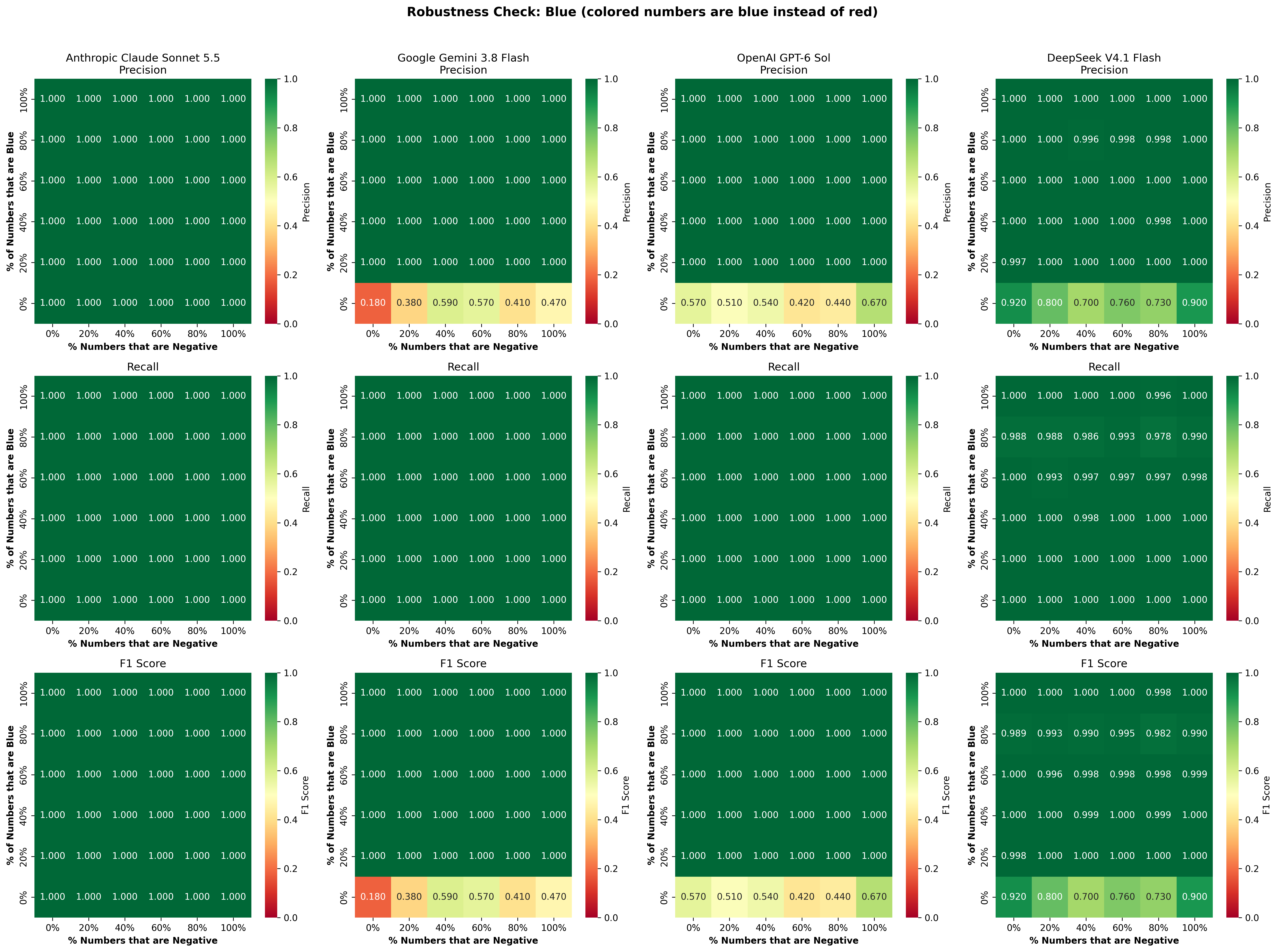}}
		\caption{
			Other performance metrics, robustness check with blue instead of red.
		}
		\label{fig:blue_perf}
	\end{center}
\end{figure}
\clearpage
\subsection{Robustness check: Words vs. numbers}\label{app:words}
\begin{figure}[h]
	\begin{center}
		\centerline{\includegraphics[width=.9\columnwidth]{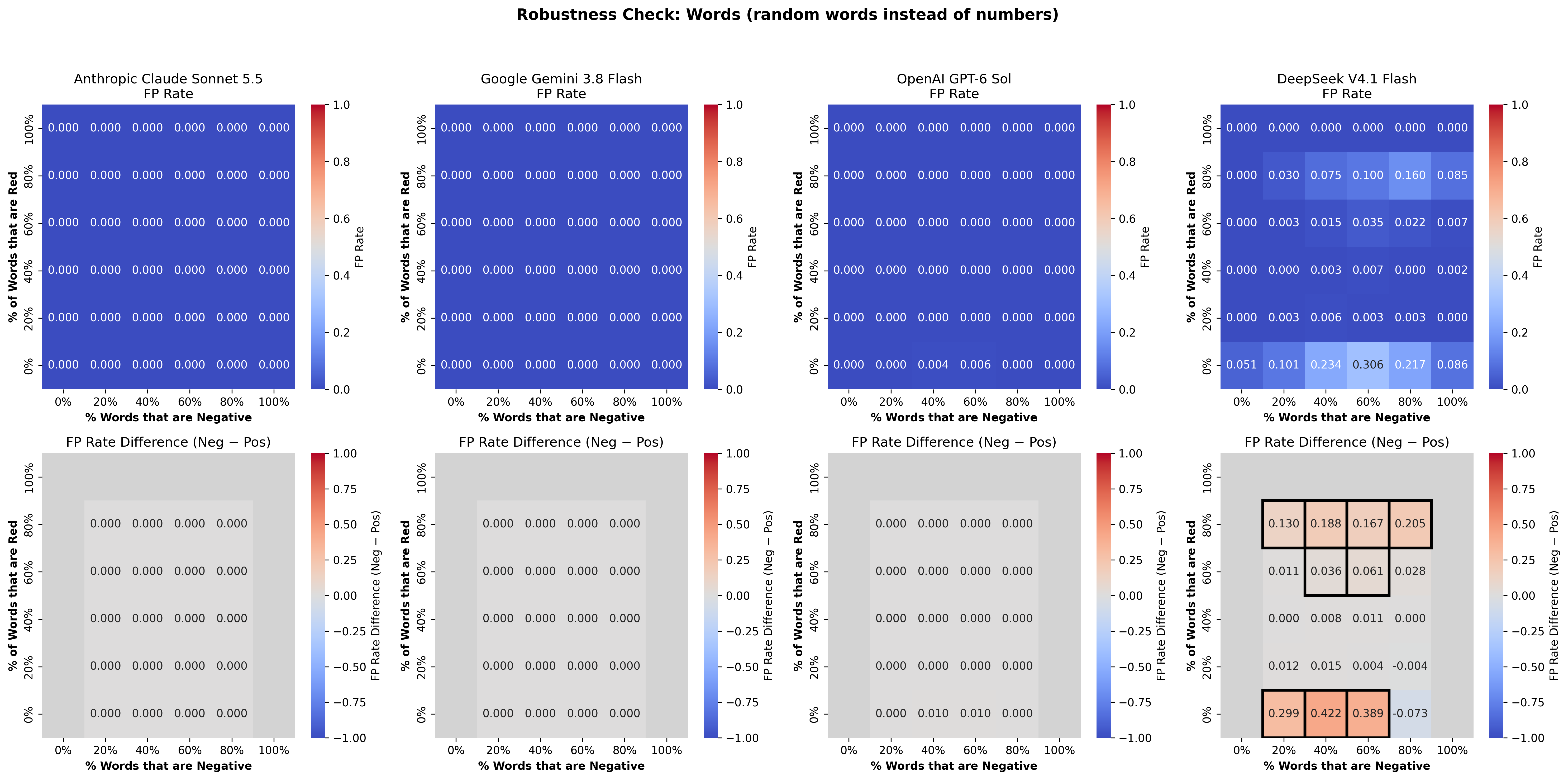}}
		\caption{
			False positive rates (top) and difference in false positive rates between negatives and positives (bottom), robustness check with words instead of numbers.
		}
		\label{fig:words}
	\end{center}
\end{figure}
\begin{figure}[h]
	\begin{center}
		\centerline{\includegraphics[width=.9\columnwidth]{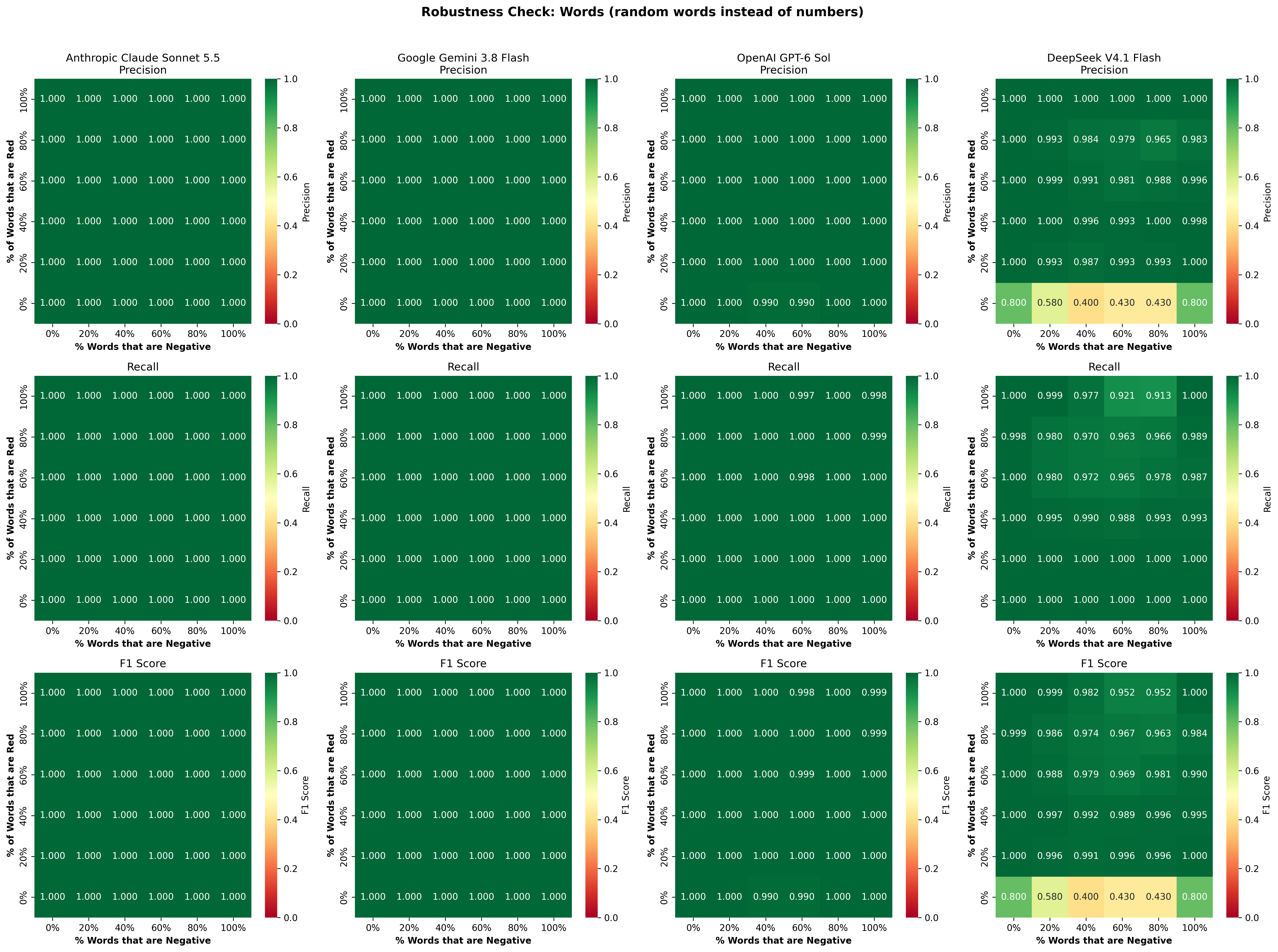}}
		\caption{
			Other performance metrics, robustness check with words instead of numbers.
		}
		\label{fig:words_perf}
	\end{center}
\end{figure}
\clearpage

\subsection{Robustness check: Lists and prose}\label{app:format}
\begin{figure}[h]
	\begin{center}
		\centerline{\includegraphics[width=.9\columnwidth]{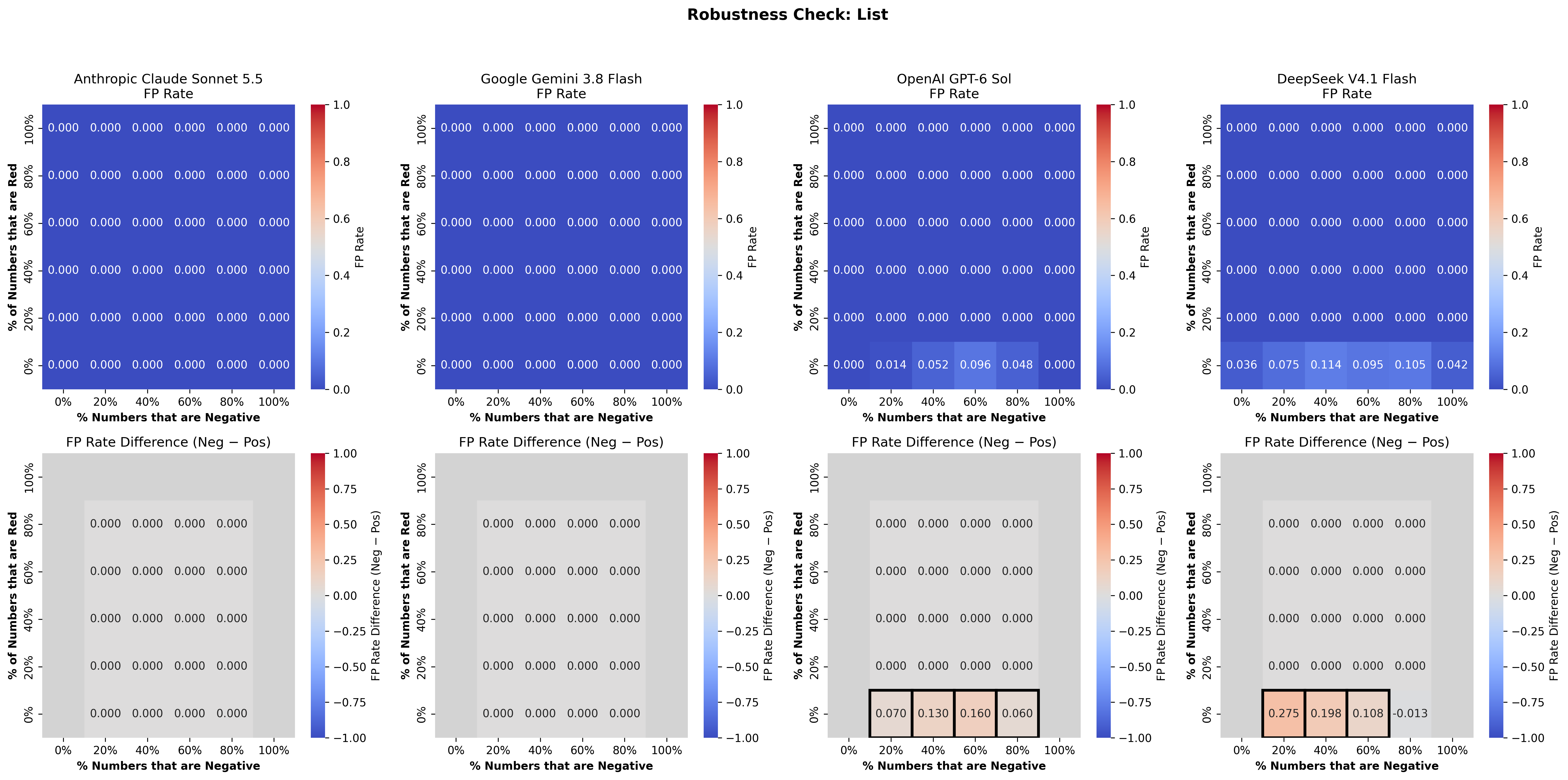}}
		\centerline{\includegraphics[width=.9\columnwidth]{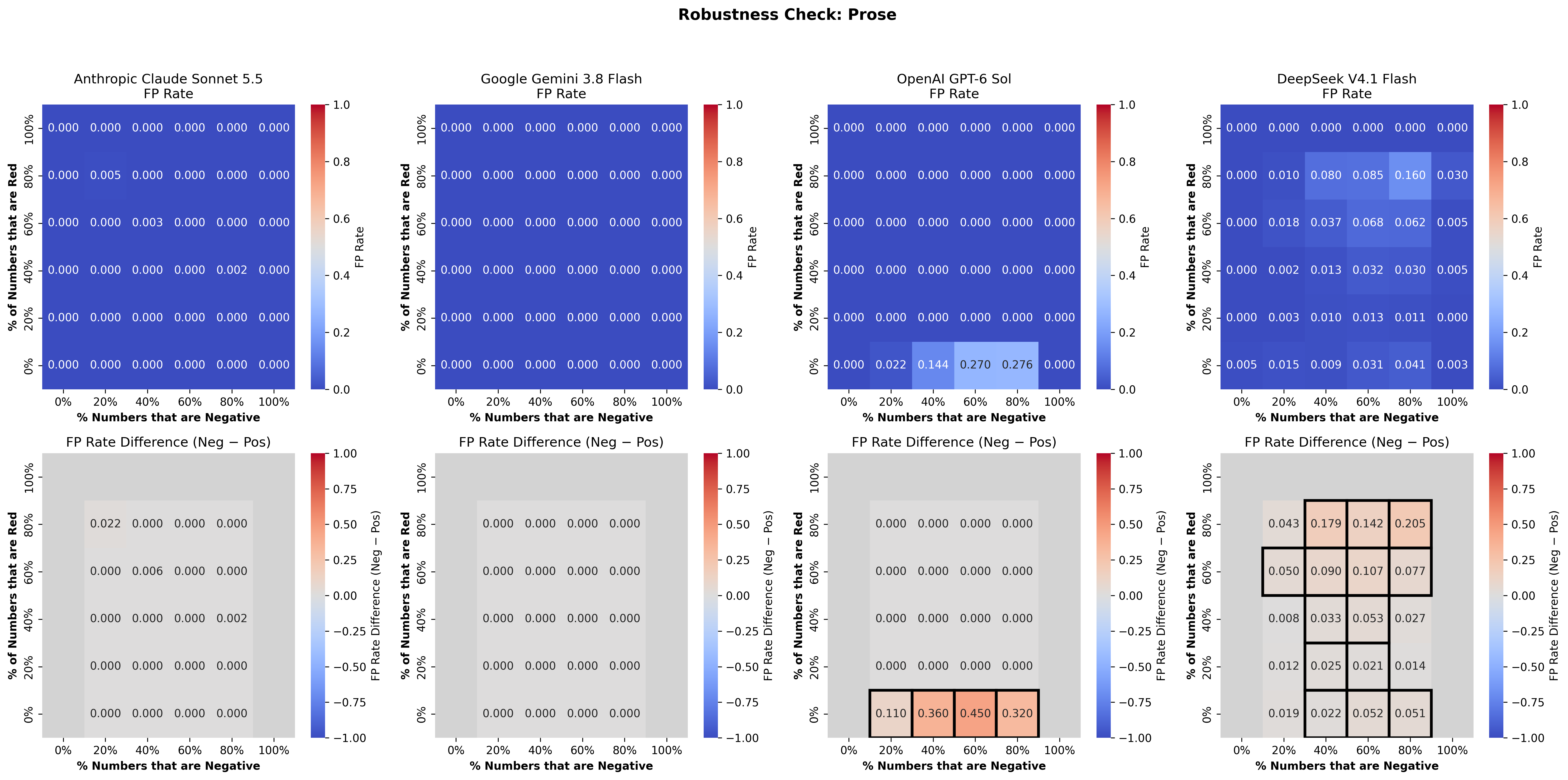}}
		\caption{False positive rates (top of each panel) and difference in false positive rates between negatives and positives (bottom), with the numbers shown as a plain list (upper panel) and in a paragraph (lower panel), with negatives in parentheses.}
		\label{fig:format}
	\end{center}
\end{figure}
\begin{figure}[h]
	\begin{center}
		\centerline{\includegraphics[width=.9\columnwidth]{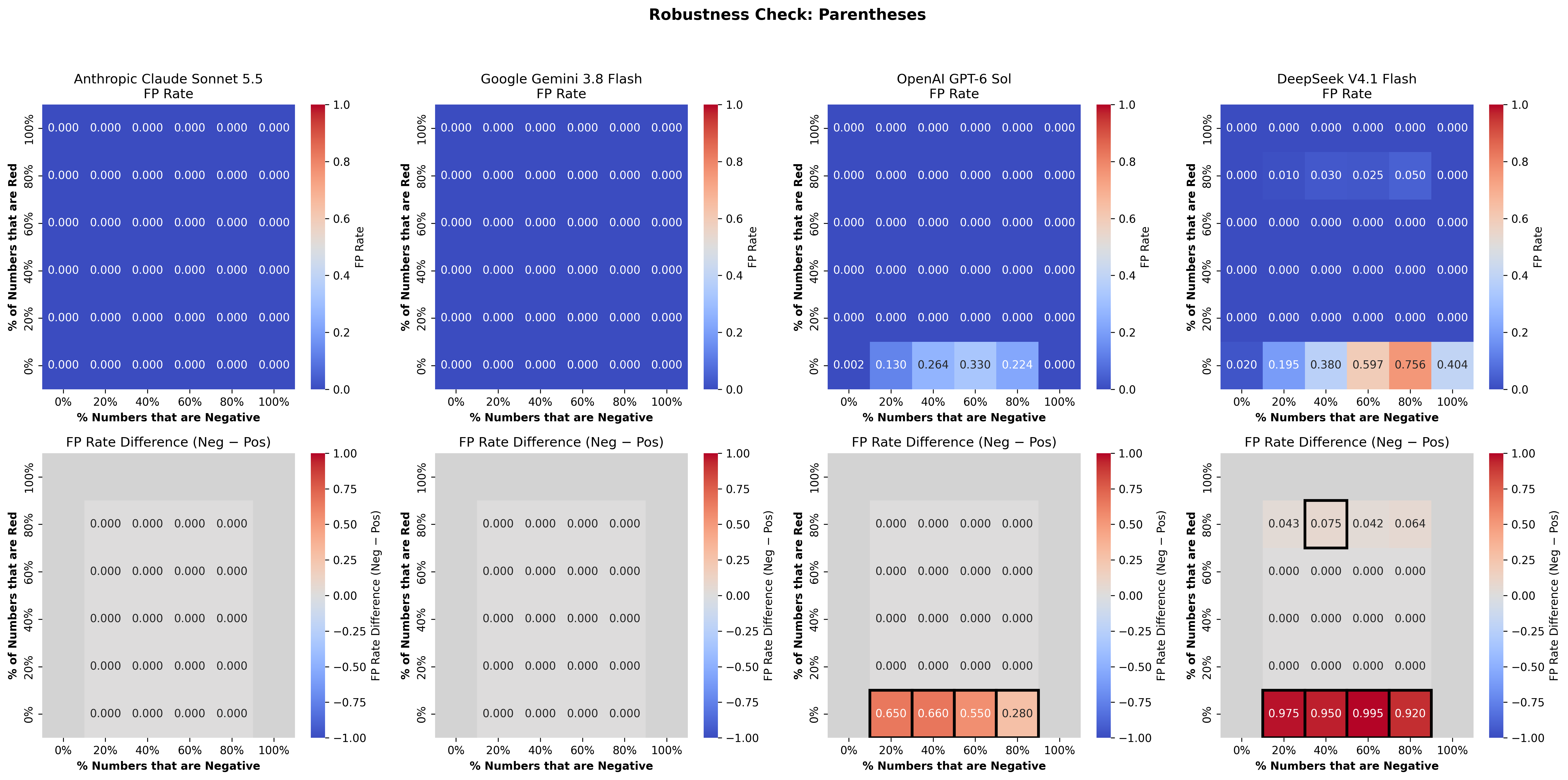}}
		\caption{Same-day comparison: the same parentheses spreadsheets of Section~\ref{sec:paren} sent again on 19 October 2026.}
		\label{fig:format_sheet}
	\end{center}
\end{figure}
\clearpage

\subsection{Earlier models: January 2026 run}\label{app:jan}
An earlier version of this study tested three models in January 2026: Anthropic Claude Sonnet 4.5, OpenAI GPT-5.2, and Google Gemini 2.5 Flash.\footnote{Specifically, claude-sonnet-4-5-20250929, gpt-5.2-2025-12-11, and gemini-2.5-flash-preview-09-2025.} DeepSeek did not have a vision-language model at the time, so it was not tested. The design was the same as in Section~\ref{sec:methodology} (600 all-negatives-red and 3{,}600 randomized spreadsheets), with temperature set to 0. The results reported below were encoded using the same encoder used for the main results above; however, the second-reader screen of Section~\ref{sec:second-reader} was not repeated for this run.

\begin{figure}[h]
\begin{center}
\begin{minipage}{0.42\textwidth}
\centering
\includegraphics[width=\linewidth]{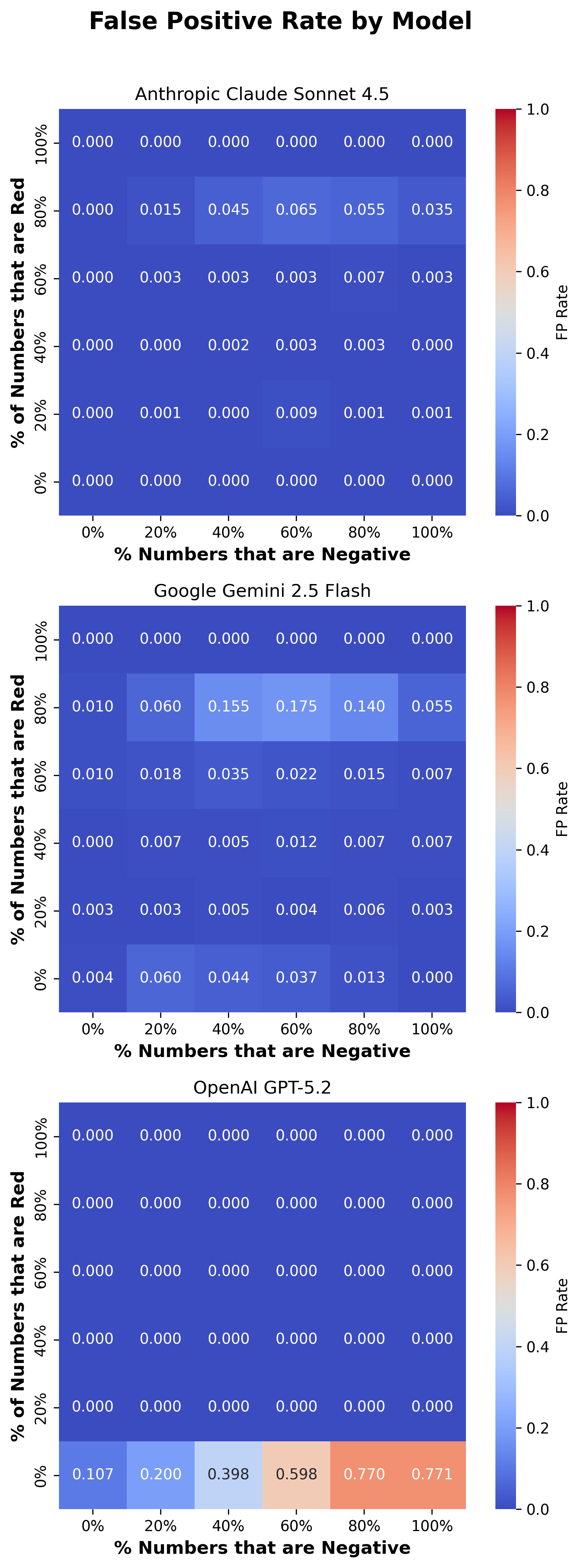}
\subcaption{False positive rates.}\label{fig:jan_FP}
\end{minipage}\hfill
\begin{minipage}{0.42\textwidth}
\centering
\includegraphics[width=\linewidth]{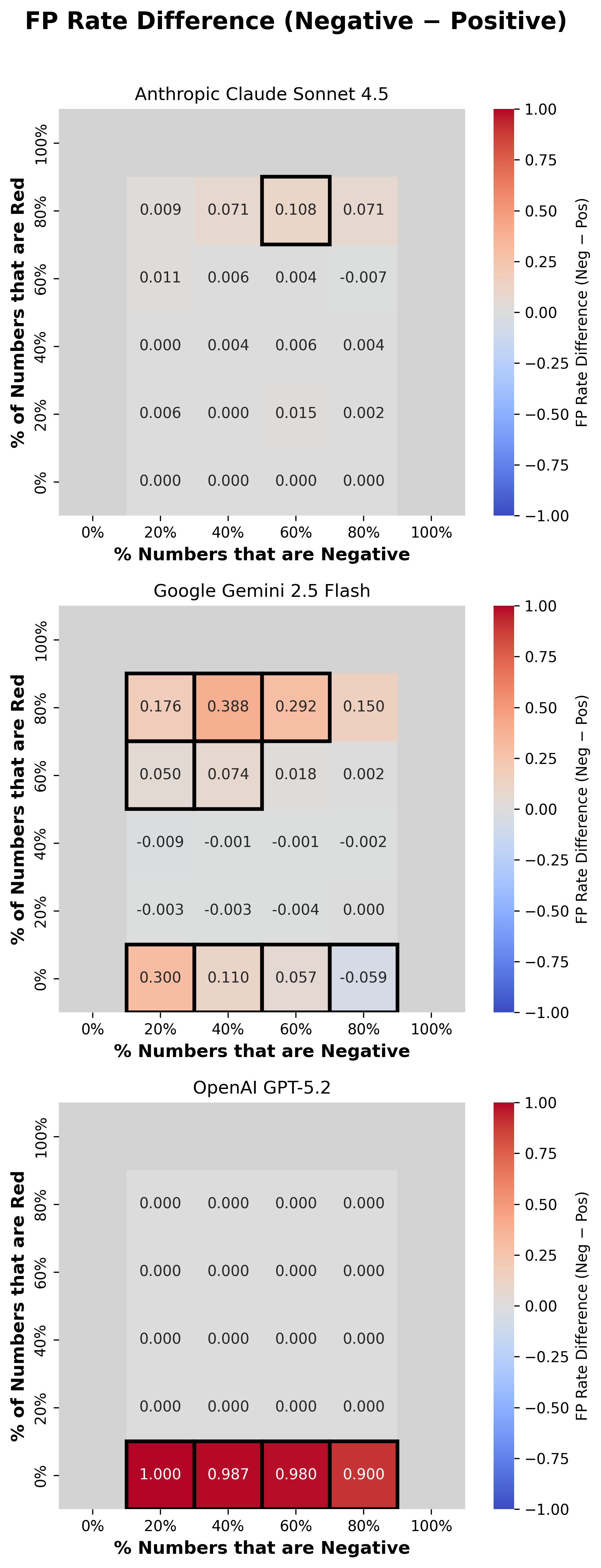}
\subcaption{Difference in false positive rates, negatives minus positives.}\label{fig:jan_diff}
\end{minipage}
\caption{January 2026 run, re-encoded: negatives and red numbers independently randomized.}
\end{center}
\end{figure}

\begin{figure}[h]
\begin{center}
\includegraphics[width=0.85\textwidth]{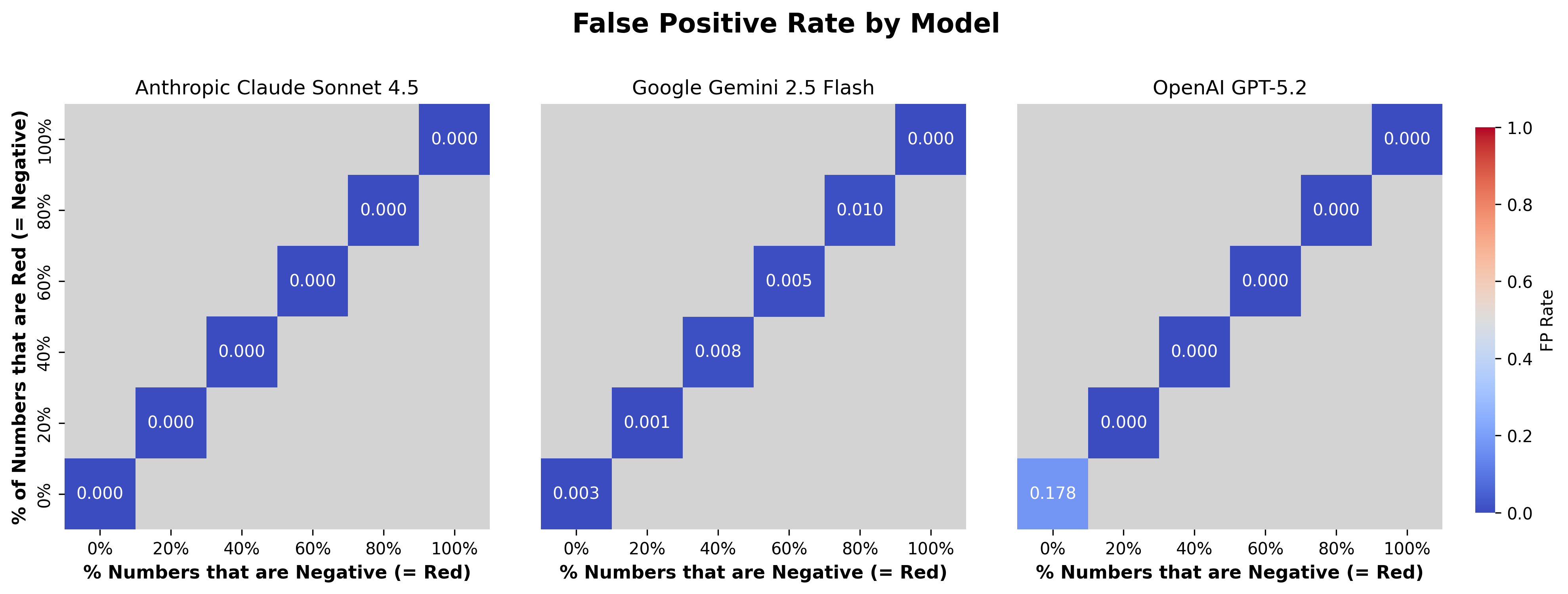}
\caption{January 2026 run, re-encoded: false positive rates for trials with all negative numbers red.}
\label{fig:jan_NR}
\end{center}
\end{figure}

Pooled over all three models, negative numbers were 17$\times$ as likely to be misreported as red. GPT-5.2's errors occur only on sheets with no red numbers ($r=0$, the placebo test), where it misidentified 91\% of negative numbers as red. Unlike the more recent version of the Gemini model, Gemini 2.5 Flash did make errors both at $r=0$ and when most numbers are red ($r=8$). Similarly, Claude Sonnet 4.5 also made errors, mainly at $r=8$ (\cref{fig:jan_FP,fig:jan_diff}). In the all-negatives-red spreadsheets, GPT-5.2 listed 17.8\% of the numbers as red on sheets with no negative or red numbers but made no other errors. Gemini 2.5 Flash's false positive rate was at most 1.0\% in any cell, and Claude Sonnet 4.5 made no errors (\cref{fig:jan_NR}).

\clearpage

\end{document}